\documentclass[10pt,twocolumn,letterpaper]{article}
\usepackage{etoolbox}
\usepackage[pagenumbers]{cvpr}
\usepackage{cvpr_preprint}
\usepackage{amsmath,amssymb}
\usepackage{booktabs}
\usepackage{graphicx}
\usepackage{subcaption}
\definecolor{cvprblue}{rgb}{0.21,0.49,0.74}
\usepackage[pagebackref,breaklinks,colorlinks,allcolors=cvprblue]{hyperref}
\hypersetup{pdftitle={FOVI-Dex: Foveation enables efficient perceptive learning of dexterous manipulation in simulation},pdfsubject={Preprint}}
\newcommand{\siref}[1]{\ref{#1}}
\newcommand{\mainref}[1]{\ref{#1}}
\newcommand{\supplementname}{Appendix}
\newcommand{\clip}{\operatorname{clip}}
\newcommand{\VFiveClutterHours}{72}
\newcommand{\VFiveOneHours}{72}
\newcommand{\VFiveEnvironmentRatio}{6.0}
\newcommand{\VFiveThroughputRatio}{4.4}
\newcommand{\VFiveTokenRatio}{8.9}
\newcommand{\VFiveFoveatedISR}{61.0}
\newcommand{\VFiveActiveISR}{55.1}
\newcommand{\VFiveHighresISR}{52.1}
\newcommand{\SwapsFoveatedMatchedSim}{90}
\newcommand{\SwapsFoveatedReal}{78}
\newcommand{\SwapsActiveMatchedSim}{52}
\newcommand{\SwapsActiveReal}{26}
\newcommand{\SwapsHighresMatchedSim}{64}
\newcommand{\SwapsHighresReal}{24}
\newcommand{\FoveationSweepBestISR}{60.5}
\newcommand{\FoveationSweepStrongestISR}{52.7}
\newcommand{\FoveationSweepNearUniformLowISR}{51.7}
\newcommand{\FoveationSweepNearUniformHighISR}{51.9}
\newcommand{\FoveationSweepReferenceISR}{61.8}
\newcommand{\FoveationSweepBestA}{0.604}
\newcommand{\FoveationMainA}{3.483}
\newcommand{\VFiveMainTableRows}{%
Foveated active & 64 {\scriptsize (1.0$\times$)} & 1248 {\scriptsize (1.0$\times$)} & 7488 & 1248 & 45.2 & 8 & 20760 {\scriptsize (1.0$\times$)} & 29563 {\scriptsize (1.0$\times$)} & 61.0 & \textbf{17.23} & \textbf{57.98} \\
 &  &  &  &  &  & 4 & 10762 {\scriptsize (1.0$\times$)} & 15390 {\scriptsize (1.0$\times$)} & \textbf{61.8} & 18.22 & 68.91 \\
\addlinespace[2pt]
Uniform active & 64 {\scriptsize (1.0$\times$)} & 1248 {\scriptsize (1.0$\times$)} & 7488 & 1248 & 45.4 & 8 & 20178 {\scriptsize (1.0$\times$)} & 28416 {\scriptsize (1.0$\times$)} & 55.1 & 18.01 & 60.59 \\
 &  &  &  &  &  & 4 & 10774 {\scriptsize (1.0$\times$)} & 15420 {\scriptsize (1.0$\times$)} & 52.3 & 18.60 & 66.34 \\
\addlinespace[2pt]
Uniform fixed (high-res) & 570 {\scriptsize (8.9$\times$)} & 208 {\scriptsize (6.0$\times$)} & 1248 & 96 & 44.9 & 8 & 4685 {\scriptsize (4.4$\times$)} & 7544 {\scriptsize (3.9$\times$)} & 52.1 & 27.74 & 60.70 \\
 &  &  &  &  &  & 4 & 2413 {\scriptsize (4.5$\times$)} & 3869 {\scriptsize (4.0$\times$)} & --- & --- & --- \\
\addlinespace[2pt]
}
\newcommand{\VFiveIndividualRows}{%
Foveated active & 43 & 72.0 & 57.7 & 18.88 & 44.39 \\
Foveated active & 47 & 72.0 & 61.2 & 16.87 & 59.53 \\
Foveated active & 51 & 72.0 & 64.2 & 15.93 & 70.02 \\
\addlinespace[2pt]
Uniform active & 43 & 72.0 & 53.2 & 16.19 & 42.57 \\
Uniform active & 47 & 72.0 & 56.1 & 18.38 & 69.36 \\
Uniform active & 51 & 72.0 & 56.0 & 19.45 & 69.84 \\
\addlinespace[2pt]
Uniform fixed (high-res) & 43 & 72.0 & 52.7 & 26.27 & 70.22 \\
Uniform fixed (high-res) & 47 & 72.0 & 53.0 & 26.36 & 66.02 \\
Uniform fixed (high-res) & 51 & 72.0 & 50.5 & 30.59 & 45.85 \\
\addlinespace[2pt]
}
\newcommand{\VFiveOneIndividualRows}{%
Foveated active & 43 & 72.0 & 65.4 & 10.60 & 69.64 \\
Foveated active & 47 & 72.0 & 65.3 & 11.00 & 62.74 \\
Foveated active & 51 & 72.0 & 64.9 & 7.74 & 64.23 \\
\addlinespace[2pt]
Uniform active & 43 & 72.0 & 61.6 & 11.76 & 70.09 \\
Uniform active & 47 & 72.0 & 63.5 & 11.52 & 55.82 \\
Uniform active & 51 & 72.0 & 62.0 & 10.68 & 71.80 \\
\addlinespace[2pt]
Uniform fixed (high-res) & 43 & 72.0 & 64.4 & 14.18 & 46.31 \\
Uniform fixed (high-res) & 47 & 72.0 & 68.4 & 9.26 & 71.97 \\
Uniform fixed (high-res) & 51 & 72.0 & 68.3 & 7.59 & 70.12 \\
\addlinespace[2pt]
}
\newcommand{\GalbotSuccessRate}{90.2}
\newcommand{\GalbotOutcomeSentence}{Across all trials, 1,804 succeeded, 28 ended with a wrong-object lift, 163 timed out, and 5 ended through another environment failure. Among successes, mean time to first goal entry was 3.07\,s (median 2.62\,s).}
\newcommand{\DemoEarlyOffset}{36.8}
\newcommand{\DemoLateOffset}{0.7}
\newcommand{\DemoRecoverySeconds}{0.60}
\newcommand{\DemoEarlyCoverage}{65.4}
\newcommand{\DemoLateCoverage}{87.2}
\newcommand{\GalbotTargetTable}{%
\begin{tabular}{lrrr}\toprule
Target & Successes / trials & Success & Mean time (s)\\\midrule
Boot & 372 / 400 & 93.0\% & 3.51\\
Classy laced boot & 319 / 400 & 79.8\% & 3.35\\
Sneaker & 348 / 400 & 87.0\% & 3.50\\
Fist & 369 / 400 & 92.2\% & 2.56\\
Cup & 396 / 400 & 99.0\% & 2.54\\
\midrule
All targets & 1,804 / 2,000 & 90.2\% & 3.07\\
\bottomrule\end{tabular}
}

\title{FOVI-Dex: Foveation enables efficient perceptive learning of dexterous manipulation in simulation}

\author{
  Nicholas M. Blauch\textsuperscript{\hyperlink{author-email}{\textdagger}}
  \quad Nicolas Moenne-Loccoz \quad Jayjun Lee
  \quad Patrick Yin \quad Asif Rana \\
  Mohak Bhardwaj \quad Jessica Yin \quad Sam Mady \quad Marilyn Reeb
  \quad Karl Van Wyk \\
  Nathan Ratliff \quad Jae-Hyun Jung \quad Ruth Rosenholtz \quad Ankur Handa
  \quad Gavriel State \vspace{1mm} \\
  NVIDIA \\
  {\tt\small\hypertarget{author-email}{\textsuperscript{\textdagger}}%
    \href{mailto:nblauch@nvidia.com}{nblauch@nvidia.com}}
    \hspace{2cm} \small \href{https://fovi-dex.github.io/}{\nolinkurl{fovi-dex.github.io}}
}

\AddToHook{cmd/@maketitle/after}{%
  \begin{center}
  \begin{minipage}{\textwidth}
    \centering
    \includegraphics[width=0.9\linewidth]{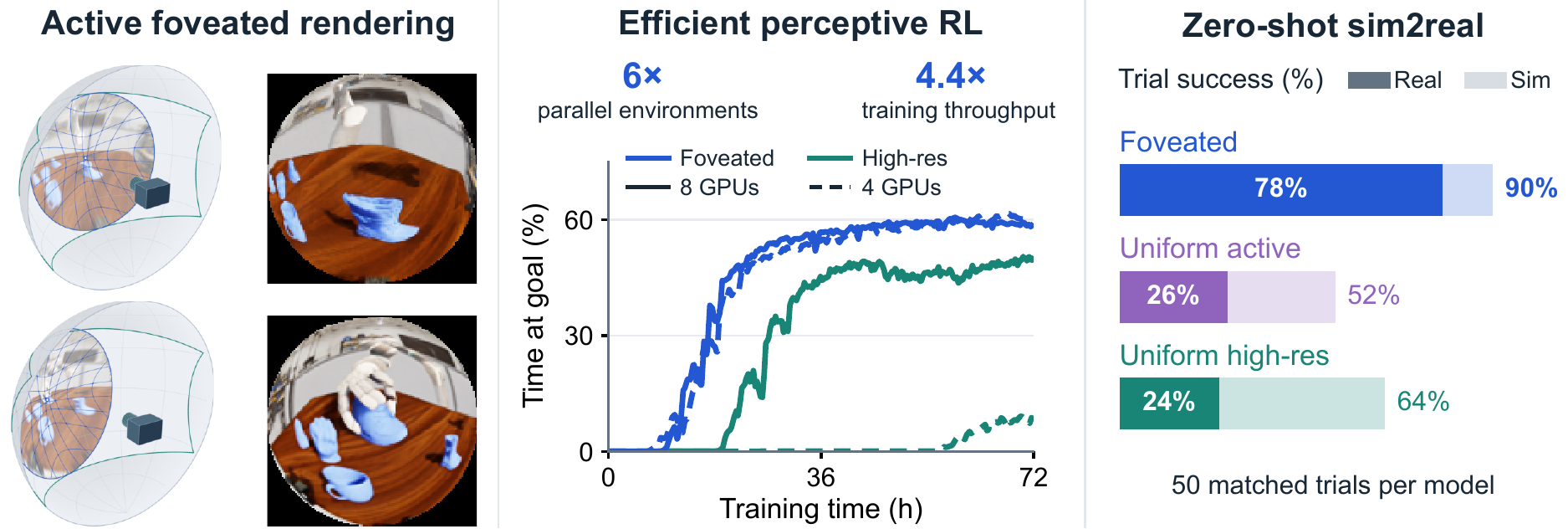}
    \captionsetup{hypcap=false}
    \captionof{figure}{\textbf{Foveation scales perceptive RL and improves sim2real transfer.}
    Left: illustration of spherical sampling and native foveated RTX inputs at initial fixation and grasp
    in one episode (Figure~\ref{fig:peripheral-selection}).
    Middle: three-seed mean learning curves highlight improved RL from increased throughput and experience diversity.
    Right: success on 50 matched sim and robot trials per model.}
    \label{fig:sim2real-highlight}
  \end{minipage}
  \end{center}
}

\begin{document}
\maketitle
\begin{abstract}
Simulation promises to support the next-generation of robot learning, yet training perception-native policies remains challenging and resource-intensive.
Here, we combine foveated ray tracing with active perception to achieve large efficiency gains: compared to a uniform resolution baseline, our approach uses 8.8x less rays and 8.9x less vision tokens, supporting 6x more
parallel environments and 4.4x higher training throughput.
We train a perception-native, language-conditioned policy to control a dexterous arm-hand to find and grasp a specific target object in clutter, with no demonstrations.
Using a fixed training budget, FOVI-Dex outperforms uniform resolution baselines, performing approximately 3x better in zero-shot sim2real transfer.
We demonstrate extensions of our approach to a stereo humanoid vision system, combining eye (software) and neck (hardware) gaze control to achieve fast and flexible visual focusing, along with a community-oriented SO-101 example in which gaze intelligently selects a target and its target-dependent goal.
Our results highlight foveation as a promising direction for sim2real robotics.
\end{abstract}

\section{Introduction}
\label{sec:intro}
Simulation has emerged as a powerful tool for training robotic policies via reinforcement learning (RL) \citep{peng_sim--real_2018, openai_solving_2019, nvidia_isaac_2025,lee_adept_2026,zhang_alphanist_2026}. As shown by AlphaGo Zero \citep{silver_mastering_2017}, with sufficient compute, removing human demonstrations can ultimately lead to super-human performance, with reinforcement learning discovering novel strategies for which demonstrations are not possible, and which learned human action priors can prevent the policy from discovering. AlphaNIST has demonstrated the success of this approach in training state-based robot policies to solve diverse NIST-board problems with emergent dexterity \citep{zhang_alphanist_2026, yin_emergent_2026, zhang_balanced_2026}. However, the success of this approach also reveals the problem for robot learning: these successes in RL training require large training scale, and have thus far eluded direct-from-perception RL.
Instead, the typical approach has been to first train a policy using cheap simulator
state variables (such as object and goal poses, or point clouds), and then subsequently distill the "teacher" into a perceptive "student" policy
\citep{lum_dextrah-g_2024,lee_adept_2026,yin_emergent_2026} via behavior cloning, or alternatively substitute estimated state at deployment
\citep{tao_silo_2026}.
Depth-based teachers have also been leveraged, which can improve performance due to a reduction in teacher-student observation gaps \citep{singh_dextrah-rgb_2025}. These approaches exploit
simulation effectively, but fail to make RGB perception truly native in the policy reinforcement learning stage.
Given the success of reinforcement learning in developing super-human capabilities \citep{silver_mastering_2017,zhang_alphanist_2026}, we ask whether we can make
direct RGB perception inexpensive enough to train fully in simulation, in a single stage.
To do so, we take inspiration from human foveated perception. The human retina concentrates
sampling near the center of gaze, with a progressive and continuous reduction in acuity into the periphery \citep{watson_formula_2014}. From an efficiency perspective, this saves both energy and space, since cortical neurons are approximately uniformly dense, and thus devote decreasing space to peripheral regions -- a phenomenon known as cortical magnification \citep{daniel_representation_1961,schwartz_computational_1980,rovamo_cortical_1978}. Compared to uniform sampling at foveal resolution, this enables the primary visual area V1 alone to save 2-3 orders of magnitude in processing cost, which compounds across the tens of visual areas that inherit its magnification; alternatively, lower resolution perception at the acuity of our 20-deg peripheral vision could take the same cost, but allow far less visual capability \citep{blauch_fovi_2026}.
Here, we introduce a foveated vision interface for training dexterous robot policies in simulation (FOVI-Dex), enabling both direct foveated rendering in simulation, and calibrated transfer to sampling from a real-world camera.
Our contribution is a complete foveated visuomotor learning system
(Figure~\ref{fig:architecture}) that performs favorably compared to matched uniform resolution baselines.
Our approach supports software-only gaze, as well as physically actuated eye movements, with hybrid software-hardware gaze control to enable stereo vision policies in common humanoid embodiments. Our approach is designed to be extensible to countless downstream applications.
\section{Related work}
\subsection{Foveated perception}
Foveated vision has a long history in computer vision \citep{weiman_logarithmic_1979,basu_alternative_1995,javier_traver_review_2010,wang_use_2021,thavamani_fovea_2021,killick_foveation_2023, da_costa_convolutional_2024,jeremie_foveated_2024}. Foveation is typically seen as a way to reduce both sensor cost (i.e. number of pixels required) and perceptual processing costs (e.g. number of tokens in a ViT) \citep{blauch_fovi_2026}.

Most relevant to the current work are recent works in robotics \citep{kerr_eye_2025,chuang_look_2025,hari_eyerobot_2026,chen_foveavla_2026}. These approaches have used offline behavior cloning (BC) of fixed datasets, and thus have considered foveation primarily from the perspective of perceptual cost reduction.
EyeRobot \citep{kerr_eye_2025} introduced an active gaze system for behavior cloning (BC) policies, where a gaze policy is trained via a combination of active-vision pretraining to learn search behaviors, along with offline reinforcement learning for vision policy learning of 360-deg camera recordings taken during demonstrations, where the vision reward is inversely proportional to the BC error. EyeRobot 2 \citep{hari_eyerobot_2026} built upon this work, removing the separate Insta360 and active pan-tilt cameras in favor of a fixed stereo pair of cameras used during both demonstrations and deployment; this stereo pair allowed the vision policy to learn 3D fixations via a stereo vision policy controlling version (direction from the midpoint of the camera rig) and vergence (how much each camera focuses inward), with vergence providing a depth signal. In both cases, a multi-scale pyramid of image resolutions was used, where each level decreases in area but maintains the same pixel count, leading to an increase in spatial acuity compared to the uniform resize of the full image.  Look, Focus, Act (LFA) \citep{chuang_look_2025} applied a similar technique, but opted for a window-based approach \citep{schmidt_segment_2025} rather than a pyramid-based one for acquiring a set of foveated image tokens, which can use less tokens than the pyramid-based approach, but retains a similar discrete set of scales.
FoveaVLA \citep{chen_foveavla_2026} reframes foveation as a variable-size crop alongside a down-scaled full image, training a vision-language action (VLA) model to output crop locations for the next frame. Compared to other vision-language models (VLMs) that use cropping as an action, FoveaVLA is unique in that it predicts a crop for a future image, allowing it to be deployed on edge hardware with the VLA prediction happening during the execution of the previous action chunk, similar to EyeRobot \citep{kerr_eye_2025,hari_eyerobot_2026} and LFA \citep{chuang_look_2025}. In summary, these prior works have shown strong promise in the application of foveated perception within common behavior cloning scenarios, where the robot learns to mimic tele-operated data. However, to our knowledge, no work has used foveated perception to train robot policies in simulation.

\subsection{Perception-native sim2real robotics}
Training robot policies in simulation is still a nascent field, as robot learning generally relies heavily on video data and behavior cloning \citep{nvidia_et_al_gr00t_2026,intelligence__07_2026}. Beyond common state-to-vision distillation recipes \citep{lum_dextrah-g_2024,lee_adept_2026,yin_emergent_2026}, some concurrent works have recently shown promise in training perception-native policies end-to-end \citep{marangola_onephase_2026}; similar to our work, their approach leverages pre-trained vision features, but has not yet been applied to high-DoF dexterous arm-hand policies, where learning is more difficult. Other works have trained policies directly in simulation, but still require offline generation or collection of expert trajectories, which may prevent RL from discovering novel solutions \citep{deshpande_molmob0t_2026,kamat_pre-training_2026}.

\begin{figure*}[t]
  \centering
  \includegraphics[width=\linewidth]{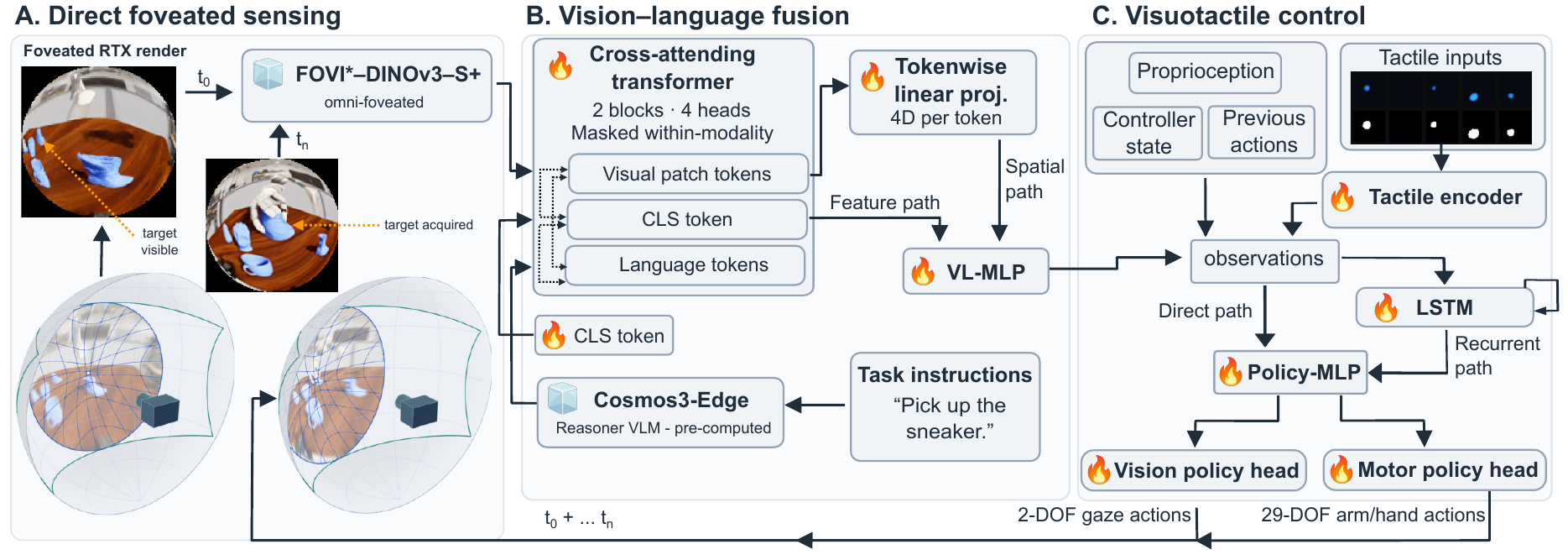}
  \caption{\textbf{Foveated vision for dexterous robot learning in simulation (FOVI-Dex)}
  \textbf{A}. Foveated rendering directly traces a foveated ray bundle, while modeling foveated sampling from a fixed camera for deployment.
  A pre-trained frozen DINOv3-S+ adapted for foveation at multiple strengths (omni-foveation) processes foveated images.
 \textbf{B}. Cross-attention fuses DINOv3 features with
  language task instructions and a learned CLS token and provides spatial and featural routes into the polciy network.
  \textbf{C}. Tactile and proprioceptive features language-conditioned vision features in a shared LSTM with separate Gaussian action heads.
  Vision and arm/hand actions close the loop. $t_0$ indicates the first time-step. $t_n$ indicates a later time step where the target has been acquired and the grasp has been initiated, shown multiple policy steps later for schematic purposes.
  }
  \label{fig:architecture}
\end{figure*}

\subsection{Foveated rendering}
Foveated rendering has typically been studied from the perspective of virtual-reality (VR), attempting to devote less resources to rendering the periphery for human subjects interacting with VR headsets \citep{patney_towards_2016, wang_foveated_2023}, and is a major source of efficiency across mainstream VR headsets. Beyond consumer entertainment, foveated rendering supports VR applications across many industries, including medical, and manufacturing. To our knowledge, foveated rendering has not yet been integrated into rendering engines for robotics workflows.

\section{Method}
\label{sec:method}
\subsection{Foveation for simulation and deployment}
We leverage and extend the open-source \texttt{fovi} toolbox \citep{blauch_fovi_2026}, which implements multiple foveated sampling algorithms for deep learning models. First, we enable foveated ray sampling in spherical coordinates, allowing for native transfer to foveated sampling of pixels from a calibrated wide-angle fisheye camera. Second, we opt to use the simplified \texttt{warped\_cartesian} mode of foveation \citep{wang_use_2021} in place of the locally \texttt{isotropic} FOVI model (Figure 1A). While this introduces some peripheral warping, its native 2D manifold enables us to leverage the \texttt{OmniLensDistortionLutAPI}, supporting real-time path traced rendering within the Omniverse RTX engine implemented in IsaacLab \citep{nvidia_isaac_2025} (see Appendix).
We generate an $N\times N$ foveated array of rays by warping a Cartesian grid according to the CMF $M(r)=1/(r+a)$, where $r$ is angular eccentricity and $a>0$ is the CMF parameter in the same angular units; we report $a$ in degrees.
 For normalized grid coordinate
$\mathbf c$, its angular eccentricity is
\begin{equation}
  r(\rho)=a\left[(1+r_{\max}/a)^\rho-1\right],
  \qquad \rho=\|\mathbf c\|_2\leq1.
  \label{eq:compact-warp}
\end{equation}
Smaller $a$ concentrates samples near fixation; $r_{\max}$ sets the
circular receptive field, whose $96.7^\circ$ angular diameter matches our calibrated camera's short side.
Grid corners outside the circle are masked to prevent an irregular warped input field resulting from the magnification function.
\paragraph{Direct rendering and fixed-camera deployment.}
A schematic is shown in Figure \ref{fig:architecture}A.
Each grid location defines a gaze-centered unit ray $\mathbf d(\mathbf c)$.
Given fixation rotation $R_t$ and calibrated fisheye projection $\Pi$,
its source-camera location is $\mathbf p_t=\Pi(R_t\mathbf d(\mathbf c))$.
Away from the optical axis, rotating the retinal ray bundle generally
changes both the shape and spacing of its projected grid; translating a
centrally calibrated pixel grid does not reproduce these rays.

During training in Isaac Lab 3.1 \citep{nvidia_isaac_2025}, we trace these rays directly from the
physical camera's optical center. Forward and inverse camera lookup
textures support the nonuniform projection within the RTX rendering and
image-reconstruction pipeline. This avoids rendering a dense fisheye image
before downsampling it. At deployment, software foveation samples the
fixed camera image at $\mathbf p_t$. Both paths mask rays outside the
calibrated source view, preserving the physical camera's visibility
constraints as gaze changes. \supplementname~\siref{app:details} gives the ray
geometry and rendering implementation.

\subsection{Language-conditioned perception and gaze}
\label{sec:perception}
\paragraph{Visual--language fusion and spatial features.}
We pre-adapt DINOv3-S+ over a range of foveation strengths ($a \in [0.001, 0.01, 0.1, 1, 10, 100, 1000]$) using FOVI's LoRA strategy \citep{blauch_fovi_2026}, with $128^2$ warped
inputs and $16^2$ patches, then freeze the encoder during robot
learning. Masked cross-attention fuses visual tokens with
precomputed language embeddings from the Cosmos3-Edge Reasoner VLM \citep{kim_cosmos_2026} and a learned classification (CLS) token
(Figure \ref{fig:architecture}B).
Fusion uses two four-head layers. Visual queries read CLS and language;
CLS/language queries also read visual tokens. In all models, after final
normalization, each visual token output is linearly projected to four channels:
64 tokens for either active model and 570 tokens for the fixed high-resolution model.
These spatial features are flattened, concatenated with CLS, and projected
to a 128-dimensional visual embedding.
A tactile encoder processes tactile inputs from the Sharpa fingertips.
Visual, tactile, proprioceptive, controller state, previous motor actions, and gaze state (for active models)
are concatenated to feed into a policy LSTM. Policy heads combine in
(Figure~\ref{fig:architecture}C).

\begin{figure*}[t]
  \centering
  \captionsetup{font=small}
  \renewcommand{\thesubfigure}{\Alph{subfigure}}
  \captionsetup[subfigure]{labelformat=simple,labelsep=space,labelfont=bf,
    font=normalsize,justification=raggedright,singlelinecheck=false,
    position=top,skip=4pt}
  \begin{subfigure}{\linewidth}
  \caption{Allocation, training throughput, and learning}
  \label{fig:ablation-allocation}
  \centering
  \footnotesize
  \setlength{\tabcolsep}{2pt}
  \resizebox{\linewidth}{!}{%
  \begin{tabular}{@{}lccccccccccc@{}}
    \toprule
    & Vision & \multicolumn{4}{c}{Per-GPU allocation} &
    & \multicolumn{2}{c}{Throughput}
    & \multicolumn{3}{c}{Learning} \\
    \cmidrule(lr){2-2}\cmidrule(lr){3-6}\cmidrule(lr){8-9}\cmidrule(l){10-12}
    Configuration (res) & \shortstack{Tokens\\{\scriptsize (increase)}}
    & \shortstack{Envs\\{\scriptsize (reduction)}}
    & \shortstack{Mini-\\batch} & \shortstack{Micro-\\batch}
    & \shortstack{Memory\\(GB)} & GPUs
    & \shortstack{Total FPS\\{\scriptsize (slowdown)}}
    & \shortstack{Rollout FPS\\{\scriptsize (slowdown)}}
    & \shortstack{Best ISR\\at ADR 50 (\%)} & \shortstack{To ADR 50\\(hours)}
    & \shortstack{To Best\\(hours)} \\
    \midrule
    \VFiveMainTableRows
    \bottomrule
  \end{tabular}%
  }
  \end{subfigure}
  \par\smallskip
  \begin{subfigure}[t]{0.32\linewidth}
  \caption{Camera observations}
  \label{fig:ablation-observations}
  \centering
  \includegraphics[width=0.9\linewidth]{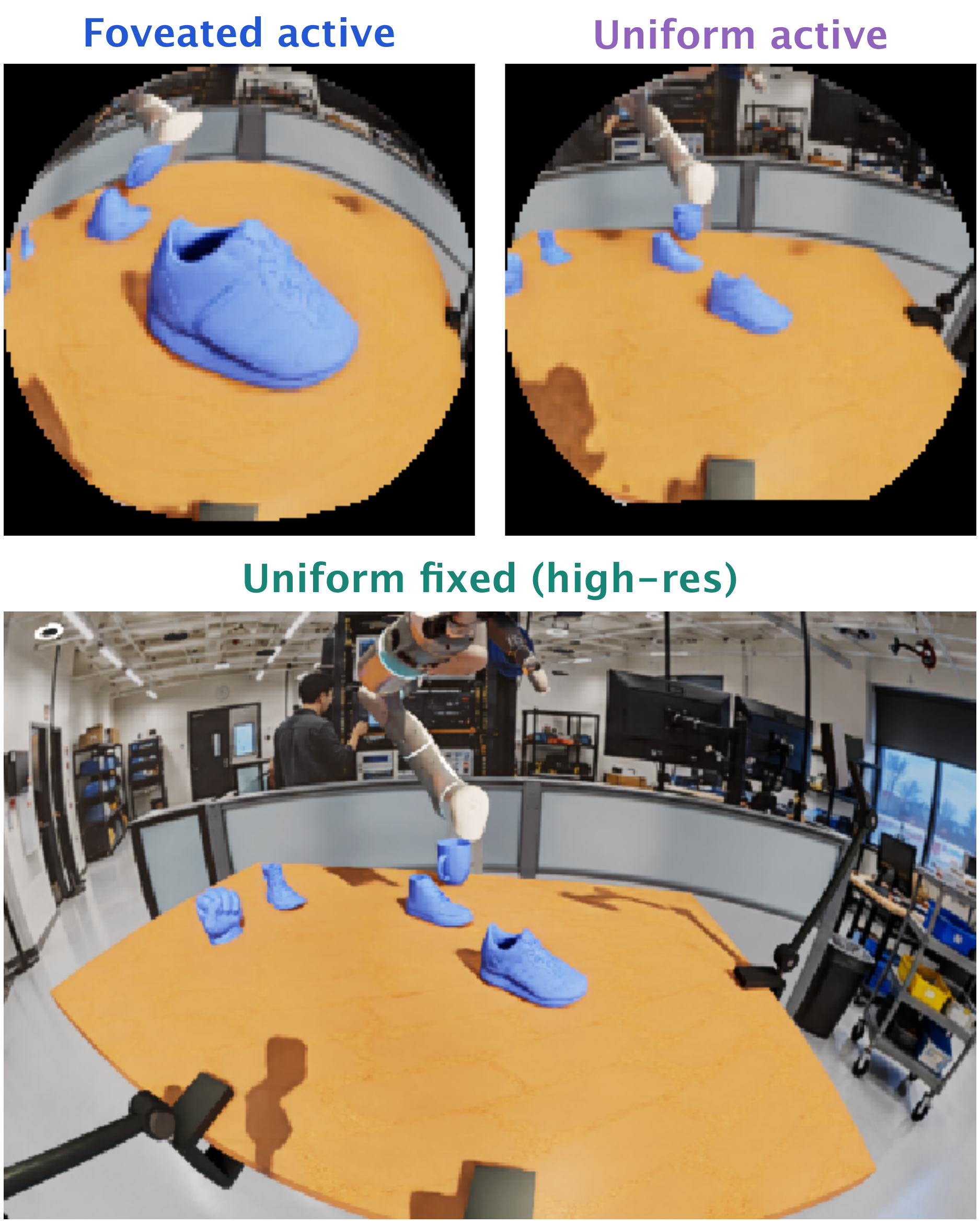}
  \end{subfigure}\hfill
  \begin{subfigure}[t]{0.66\linewidth}
  \caption{ISR vs. wall-clock time}
  \label{fig:ablation-success-vs-time}
  \centering
  \includegraphics[width=0.85\linewidth]{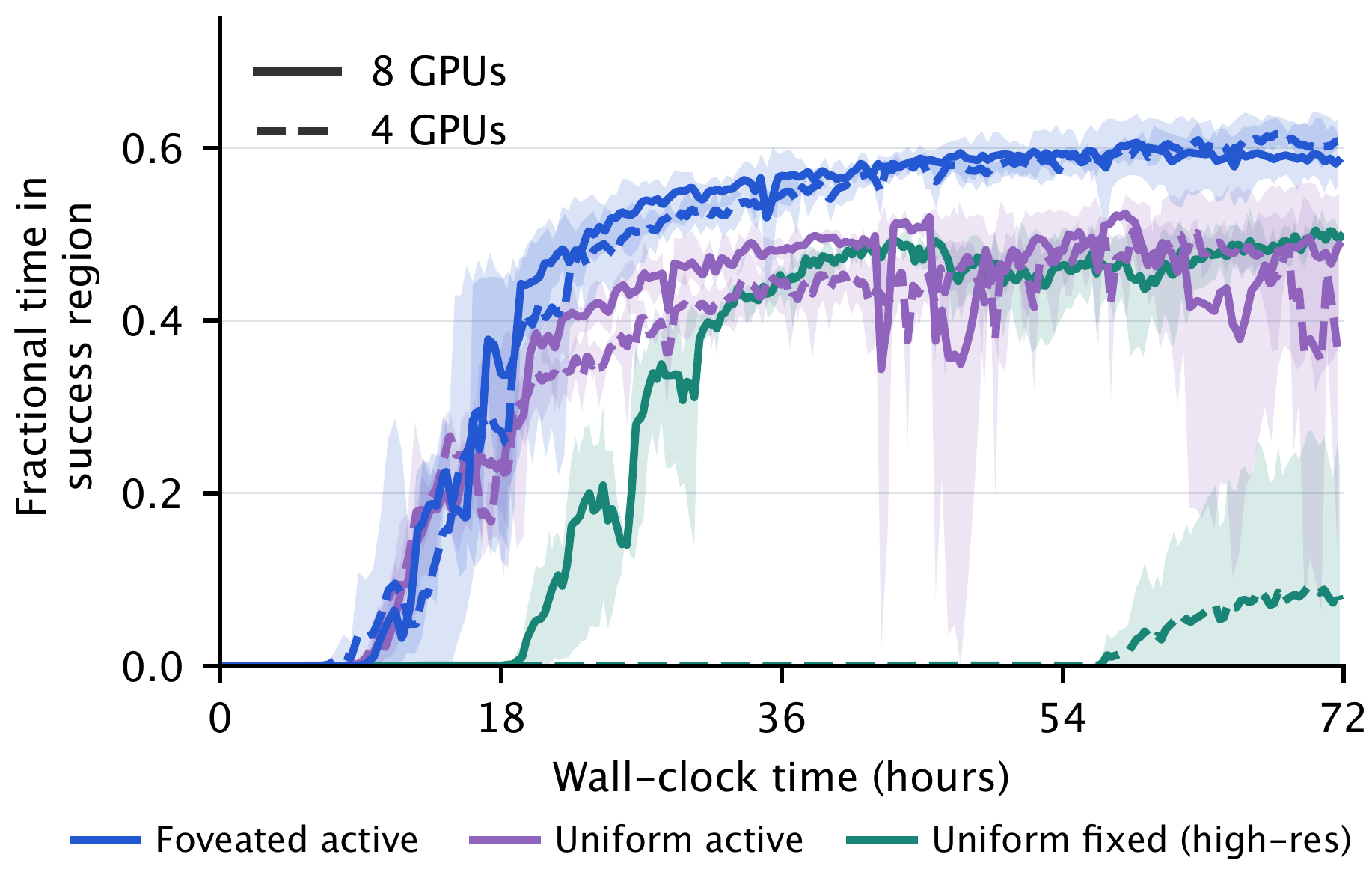}
  \end{subfigure}
  \caption{\textbf{Visual ablations and performance.}
  \textbf{A:} Memory is calibration peak in decimal GB. FPS counts control
  steps across all ranks, time-weighted over complete L40S
  runs and averaged across seeds; parentheses compare to foveated active
  at the same GPU count. Learning entries average three seeds' best ISR
  at ADR~50 within \VFiveClutterHours{} hours, time to ADR~50, and time to
  that evaluation. Dashes indicate no qualifying high-resolution
  four-GPU endpoint.
  \textbf{B:} Model perceptual inputs for a sneaker instruction. For this
  illustration, both active views fixate the instructed target using its
  three-dimensional position; no learned policy is executed.
  Uniform fixed high-resolution input is shown below the two active inputs.
  \textbf{C:} Eight-GPU (solid) and four-GPU (dashed) equal-weight seed means
  and minimum--maximum ranges. Evaluations follow each run's current ADR level.}
  \label{fig:ablation-overview}
  \end{figure*}

\paragraph{Learning where to look.}
The active policy predicts a two-dimensional displacement of fixation
that determines the virtual camera's pan--tilt direction.
The physical camera remains stationary. The idealized model applies this
orientation exactly, without actuator lag or acceleration dynamics.
Gaze is held until the next control update. Gaze is supervised by a look-at
teacher derived from the instructed object's simulator position. Both
active variants receive this same supervision. The actor must infer the
target from its sensory inputs at deployment: privileged  target positions
provide training targets, not actor observations. Gaze is thus learned
with online supervision, while the motor policy is learned with online reinforcement learning.

\paragraph{Motor learning and control.}
Motor learning uses PPO \citep{schulman_proximal_2017} with a privileged
critic; the actor receives only deployable observations and action history.
A geometric fabric converts palm-pose and hand targets into reactive
joint motion for a Flexiv Rizon 4s arm and Sharpa Wave W02 hand
\citep{van_wyk_geometric_2024,lum_dextrah-g_2024,lee_adept_2026}.
The same interface runs
in simulation and on the robot at 60\,Hz. Four-step action chunks provide
successive targets while the fabric updates at every control
step.

\section{Experimental protocol}
\label{sec:protocol}
\paragraph{Task and curriculum.}
A language prompt names one of five objects on a table; the robot must
select, grasp, and lift it to an elevated goal. Objects share a uniform
blue color, requiring shape-based discrimination. All configurations
use the same single calibrated fisheye camera and task. We measure
time in success-region (ISR), the fraction of evaluation time that the
target is within 10\,cm of the goal, occasionally referred to as "time at goal (\%)".
This measure rewards reaching the
goal promptly and maintaining the grasp.

Automatic domain randomization (ADR) \citep{openai_solving_2019} increases with
task progression. Increasing levels
expand reset perturbations, joint dynamics and observation noise, and
texture diversity, while annealing lift shaping and arm speed limits.
Camera pose, clutter layout, lighting, and material appearance already
vary at level zero (\supplementname~\siref{app:adr}).

\paragraph{Visual controls and resource allocation.}
Our main, foveated active vision model, uses CMF $a=\FoveationMainA^\circ$;
a matched low-resolution uniform active vision (uniform active) uses
$a\approx9.67\times10^4$ degrees, closely approximating uniform angular sampling. Both have
the same circular field, $128\times128$ image, low-res adapted encoder, and gaze
teacher. The uniform fixed control uses a $300\times480$ rectangular
fisheye image and standard DINOv3-S+, without a gaze policy.
Policy observations are shown in Figure \ref{fig:ablation-observations}.

We calibrate per-GPU environment counts for an approximately 45\,GB peak
memory budget.
The resulting allocations are 1,248 environments for each active model
and 208 for the high-resolution model (Figure \ref{fig:ablation-allocation}).
Training uses four or eight L40S GPUs, scaling total environment count linearly with GPU count.
We train three seeds per configuration, for a fixed duration of 72 hours.

\section{Results}
\label{sec:results}
\subsection{Foveated vision is efficient and precise}
Figure 3A compares the allocation, training throughout, and learning results of our foveated model
and the two uniform baselines.
Foveation supports \VFiveEnvironmentRatio$\times$ more environments per
GPU and \VFiveThroughputRatio$\times$ higher measured training throughput
on eight GPUs than the high-resolution fixed control, with
\VFiveTokenRatio$\times$ fewer visual tokens derived from 8.8x less primary rays/pixels
(Figure~\ref{fig:ablation-overview}).
Under these matched-memory allocations, at eight GPUs,
the foveated model achieves best-ISR-at-ADR-50 of \VFiveFoveatedISR\%, compared with
\VFiveActiveISR\% for uniform active and \VFiveHighresISR\% for uniform
fixed.

Both active variants reach ADR~50 at similar times, whereas the fixed
high-resolution model takes longer. All eight-GPU seeds reach that level;
none of the four-GPU high-resolution seeds does within the training budget.
Foveation retains its advantage over uniform active perception with 4
GPUs, and shows no degradation compared to 8 GPUs, demonstrating the benefit of its larger number of environments per GPU.
These results reflect a coupled perception-and-learning budget:
the lower-cost representation allows more interaction, while its sampling
pattern preserves task-relevant information.

\begin{figure*}[t]
  \centering
  \includegraphics[width=0.9\linewidth]{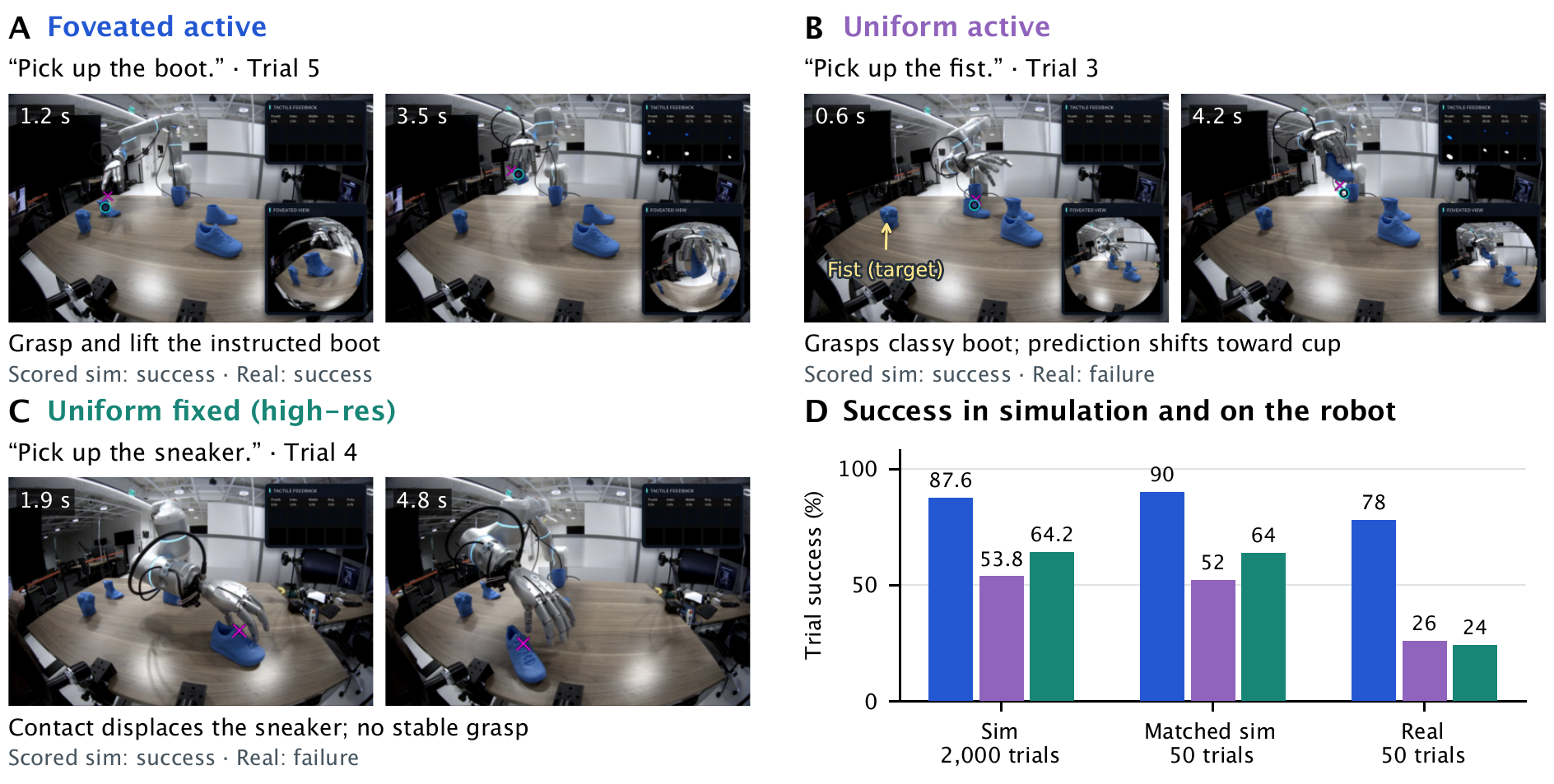}
  \caption{\textbf{Zero-shot transfer to the physical robot.}
  \textbf{A:} Foveated active perception grasps and lifts the instructed boot.
  \textbf{B:} Instructed to pick up the fist, uniform active low-resolution
  perception targets and grasps the classy laced boot; its auxiliary prediction
  (magenta cross) then shifts toward the cup.
  \textbf{C:} Uniform fixed high-resolution perception reaches the correct
  sneaker but displaces it across the table without securing a grasp,
  consistent with a spatial localization or grasp-execution error.
  All three illustrated layouts succeeded in their original scored simulation
  trials. Frames show physical recordings; timestamps are not aligned across
  trials. These examples illustrate behavior, not failure-mode frequencies.
  \textbf{D:} Terminal success for one checkpoint per model, using the colors
  of A--C. The matched 50 simulation trials are the first 50 of the full 2,000 trials.}
  \label{fig:swaps-success}
\end{figure*}

\paragraph{Zero-shot robot transfer.}
\label{sec:robot-transfer}

To evaluate zero-shot sim2real transfer, we construct a 5-object task containing 3 similar shoe categories,
procedurally generate 2000 trials with different object positions and language instructions, and use software-based active gaze from
a fixed fisheye camera. We select
the best-performing seed from each model type.
While the foveated model outperforms both baselines in simulation,
it outperforms even more strongly in the real-world (Figure~\ref{fig:swaps-success}D).
The foveated model exhibits a 12-percentage-point sim2real gap (\SwapsFoveatedMatchedSim\% to \SwapsFoveatedReal\%), whereas both uniform models
struggle in real-world transfer (low-res active: \SwapsActiveMatchedSim\% to \SwapsActiveReal\%; high-res: \SwapsHighresMatchedSim\% to \SwapsHighresReal\%).
Qualitatively, the uniform active model often chooses the wrong object,
whereas the high-res model often fails at precise 3D localization and grasping.

\begin{figure}[t]
  \centering
  \includegraphics[width=0.96\linewidth]{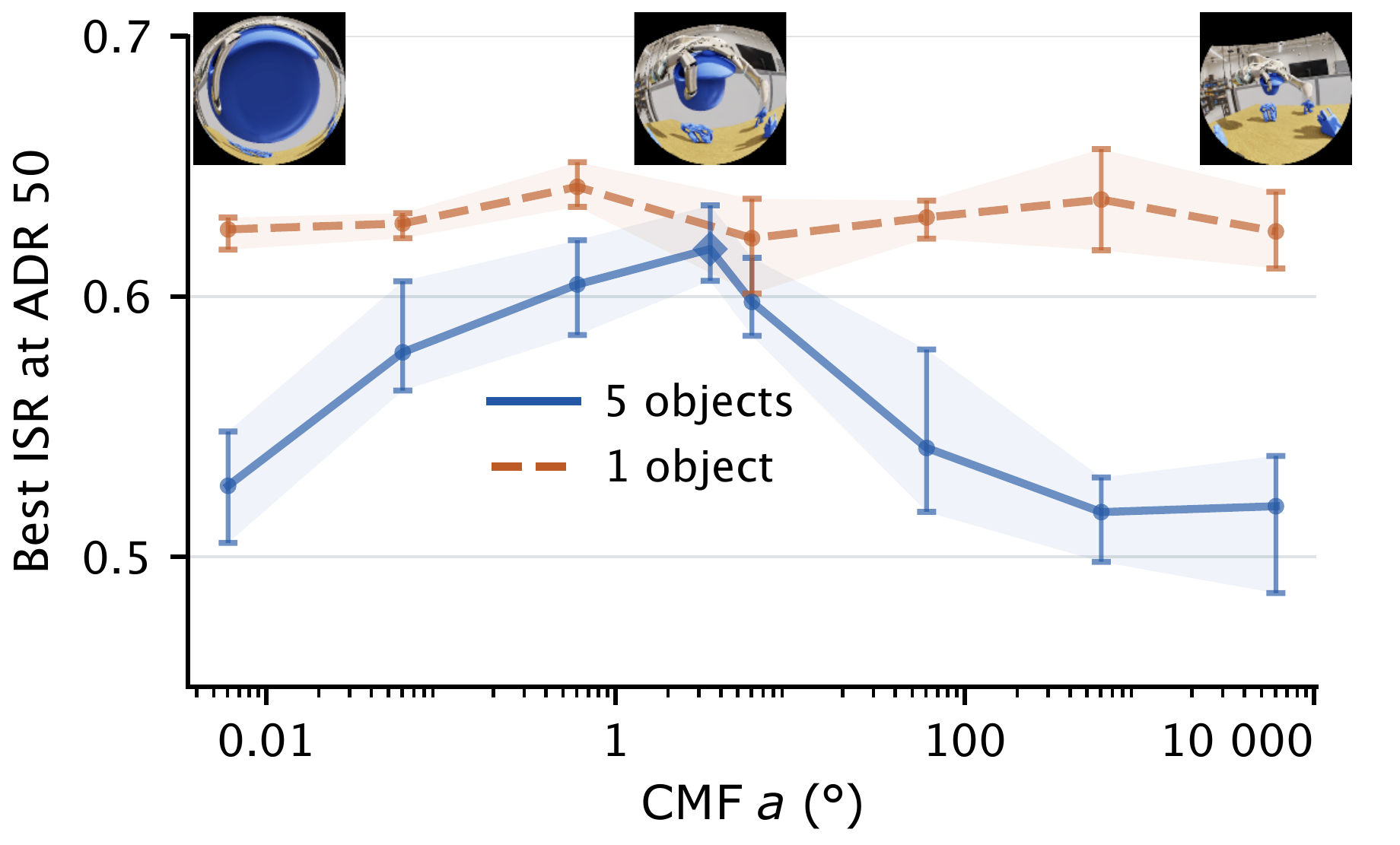}
  \caption{\textbf{Foveation strength across tasks.}
  Smaller CMF $a$ means stronger foveation.
  Mean and full range across three seeds of best recorded ISR at ADR~50,
  with four GPUs per sweep run. The diamond marks the five-object main model.
  }
  \label{fig:foveation-strength}
\end{figure}

\paragraph{How much foveation?}
\label{sec:foveation-strength}
To assess the effect of the foveation strength on task performance, we sweep seven values of the CMF $a$ parameter on the five-object task, training three seeds using four GPUs, holding all else fixed (Figure \ref{fig:foveation-strength}).
Intermediate foveation gives the strongest results: the best new setting,
$a=\FoveationSweepBestA^\circ$, achieves mean per-seed peak ISR of
\FoveationSweepBestISR\%, versus \FoveationSweepStrongestISR\% at the
strongest foveation and
\FoveationSweepNearUniformLowISR--\FoveationSweepNearUniformHighISR\% at
the two near-uniform settings. The main setting reaches
\FoveationSweepReferenceISR\%. The findings demonstrate a benefit for interemediate foveation, providing both fine-grained detail and usable peripheral context, in line with earlier results in image recognition \citep{blauch_fovi_2026}. Notably, the best values are close to the human value, which has been estimated at $a=0.75$ \citep{horton_representation_1991}, but slightly less; one reason for this may be the overall higher resolution of human vision \citep{watson_formula_2014}.
In a simpler one-object variant of the task without clutter, we find no effect of foveation, illustrating that fine-grained perceptual tasks (requiring wide field-of-view) stand to benefit most from foveation (see also Figure \siref{fig:ablation-one-object-individual-overview}).

\subsection{How peripheral evidence guides the next look}
\label{sec:peripheral-selection}
\begin{figure*}[t]
  \centering
  \includegraphics[width=0.9\linewidth]{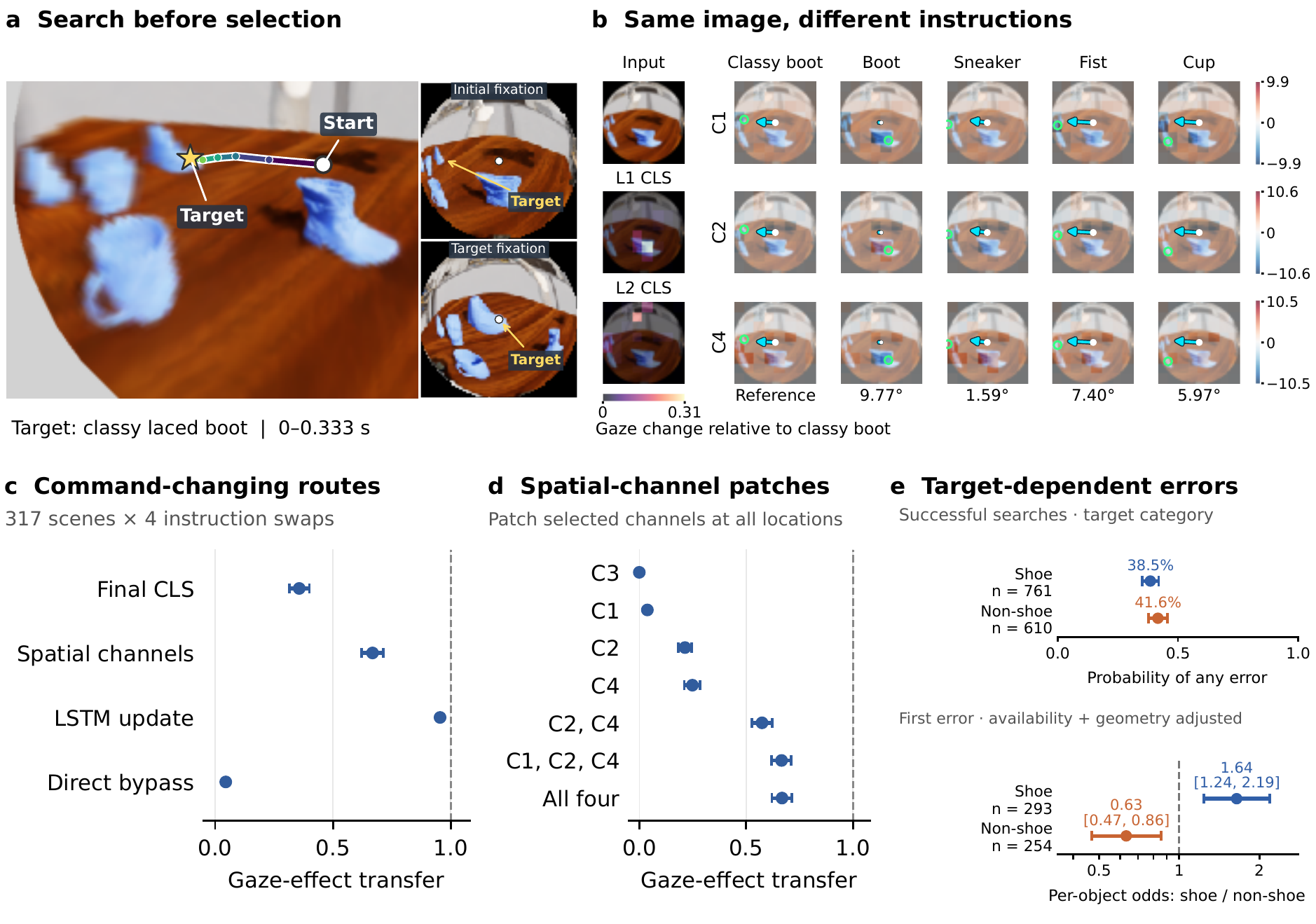}
  \caption{\textbf{Peripheral information, command pathways, and structured errors.}
  \textbf{a:} Search until the first target fixation (star), colored purple to
  yellow. The background reprojects the initial retinal image into fisheye
  coordinates; cortical insets show initial (top) and target (bottom) fixations.
  \textbf{b:} One initial image under all five instructions (case 13, 0\,s;
  the same layout as \textbf{a}, from a separate capture). C1/C2/C4 share scales
  across instructions and scene times; green rings mark requested objects.
  Cyan arrows show predicted gaze at the end of one action chunk;
  numbers below C4 give endpoint angular separation from the classy-boot
  reference, with zero recurrent state. L1/L2 CLS attention is normalized
  within visual keys per head, then averaged; both use the classy-boot
  instruction and a shared color scale.
  \textbf{c,d:} Alternative-instruction donor patches to whole outputs or
  selected spatial channels in 317 initial peripheral scenes, four alternatives
  each. One equals the aligned full-swap gaze effect. Bars show 95\% scene-bootstrap intervals.
  \textbf{e:} Top: probability of any pre-target fixation error among successful
  searches starting on background and reaching the target before displacement.
  Bottom: geometry-adjusted shoe/non-shoe distractor odds conditional on an error.
  Points and bars show posterior medians and 95\% credible intervals.}
  \label{fig:peripheral-selection}
\end{figure*}

How do foveated models find target objects to support dexterous arm-hand grasping? Do they effectively utilize peripheral context,
or simply gaze around until finding a target object?
To find out, we perform interpretability analyses on the vision-language fusion network,
and analyze learned behavior (Figure~\ref{fig:peripheral-selection}).

\begin{figure*}[t]
  \centering
  \includegraphics[width=0.85\linewidth]{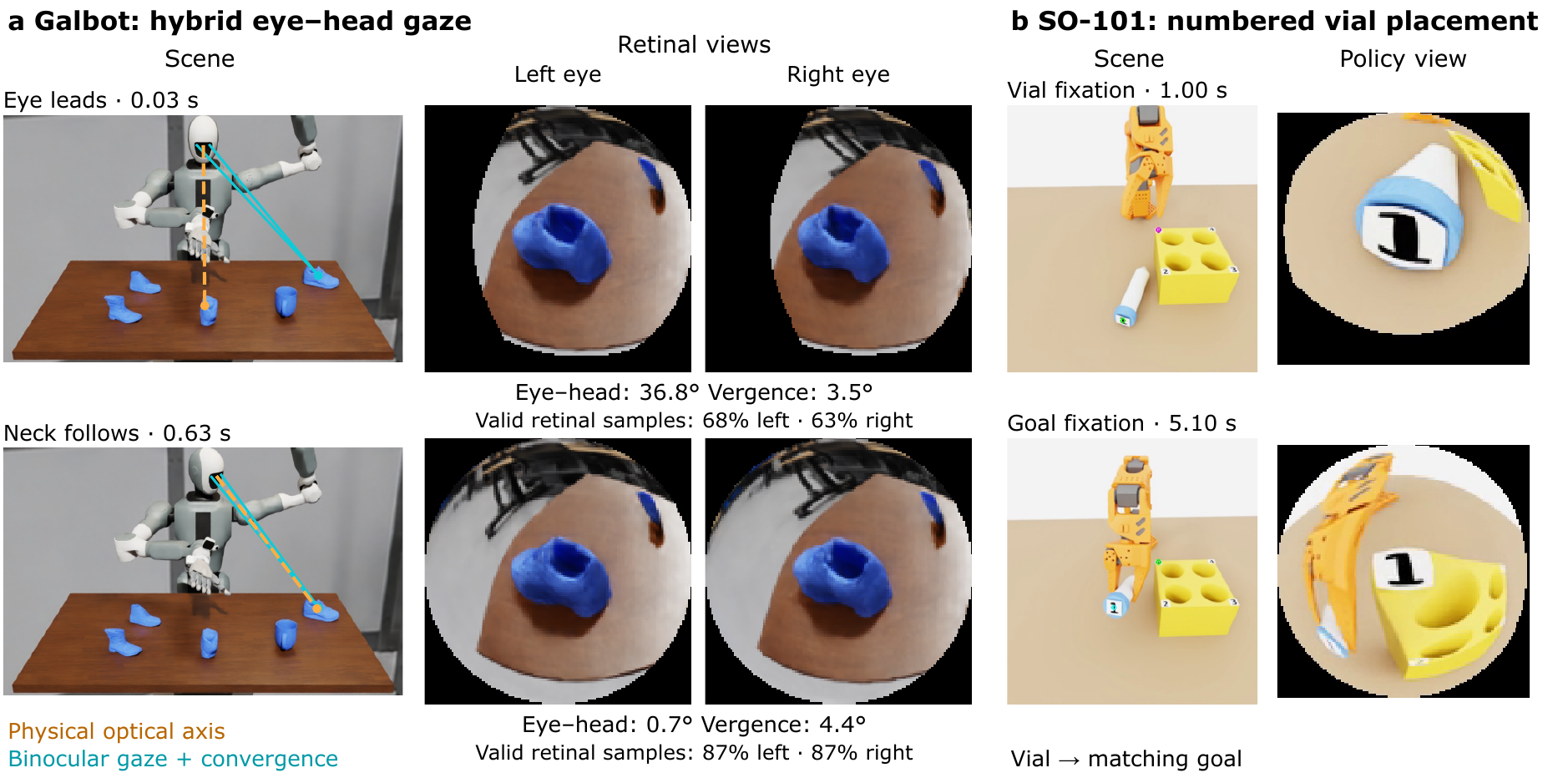}
  \captionsetup{font=small}
  \caption{\textbf{Foveated control across embodiments.}
  \textbf{a, Galbot:} commanded sneaker fixation with stationary arms.
  Software gaze (cyan) precedes the physical optical axis (orange);
  neck motion restores retinal coverage.
  Eye--head separation falls from \DemoEarlyOffset$^\circ$ to
  \DemoLateOffset$^\circ$ in \DemoRecoverySeconds\,s.
  Black retinal samples lie outside the physical cameras' fields of view.
  \textbf{b, SO-101:} learned gaze switches from the numbered vial to its
  matching goal after grasping. All images are simulated; Galbot success
  is evaluated separately with learned actions.}
  \label{fig:embodiments}
\end{figure*}

We plot an illustrative scan-path example in Figure~\ref{fig:peripheral-selection}A, in which the "classy laced boot" target is located peripherally. The policy identifies the peripheral target and begins motion towards it, taking multiple steps en route due to the restricted delta action.
It reaches the target in 0.333\,s without a sampled distractor fixation; the cortical insets show the initial view and the first fixation on the target.

To demonstrate the model's sensitivity to language instructions, we recompute vision-language fusion under all five
object instructions, holding recorded visual tokens fixed (Figure \ref{fig:peripheral-selection}B). Layer-1 CLS attention, normalized within visual keys
per head and then averaged, retains its spatial pattern, since language attention is not yet incorporated.

The signed spatial channels
leaving fusion (Figure \ref{fig:architecture}, "spatial path") change with the instruction. In the illustrated scene,
requesting the boot, classy boot, or fist increases channel 2 and decreases
channel 4 near the corresponding object relative to other instructions.
The sneaker instruction also highlights the classy-boot distractor, while
the cup instruction gives a weak local response. Cyan arrows show the predicted
gaze movement over one action chunk with image and body inputs fixed
and zero recurrent state. Values below C4 give the angular separation from the
classy-boot endpoint: the sneaker command differs by $1.59^\circ$.
These single-scene angular changes illustrate the instruction effect;
we next quantify this transfer with targeted analysis.

We collect 317 initial observations with the original target at least $10^\circ$
from gaze, and change the instruction to each alternative while fixing
image, body inputs, and prior (initialized) recurrent state. We transplant an activation
group from that alternative-instruction pass into the original pass.
Transfer measures how much of the gaze-command change caused by switching instructions is reproduced by patching an activation group.
We express tilt and pan in retinal radii, project the patch-induced change onto the full instruction-induced change, and pool across scenes.
A value of one means the patch reproduces the full change along that direction.

Patching final spatial channels (Figure~\ref{fig:peripheral-selection}C) transfers 0.67 of this effect, versus
0.36 for final CLS, demonstrating that these spatial channels are serving the intended role of highlighting
task-specific information for the policy to use to guide fixations.
We further test the role of the LSTM vs. direct (full post-attention visual/proprio/tactile input) routes
to the vision policy head. The newly computed LSTM state transfers 0.95, versus
0.05 through the direct input bypass, demonstrating a learned dependence on the recurrent, history-dependent route.
Next, we target individual spatial feature channels (Figure~\ref{fig:peripheral-selection}D), finding that
C2 and C4 play a dominant role, with a weaker role for C1 and insignificant role for C3.

Last, we characterize the behavioral patterns in successful trials starting with a central background and reaching the target before object displacement (Figure \ref{fig:peripheral-selection}E). We find that non-target objects are visited on 38.5-41.6\% of successful trials, providing a rich source of data for visual error analysis.
Accounting for unequal candidate counts, eccentricity, and angular area, we find that
shoe targets favor errors on other shoes, whereas non-shoe targets favor errors on other non-shoes (Figure \ref{fig:peripheral-selection}E).
These results are consistent with the vision policy being driven by imperfect target-conditioned evidence.
\supplementname~\siref{app:peripheral-selection} gives sampling, interventions,
controls, and decoding results.

\subsection{Extensions to other embodiments}
\label{sec:embodiments}
To demonstrate the generality of our approach, we train two additional robot embodiments, retaining
the frozen vision and language encoders, fusion, and policy architecture, with embodiment-specific
controllers (Figure~\ref{fig:embodiments}).
The Galbot G1 is a humanoid robot containing a stereo pair of eye cameras, an ideal use-case
for foveated vision, and a proper example of extending the humanoid form factor to the visual system.
Gaze control for the Galbot combines immediate
software eye movements with a slower physical neck servo, compensating
for neck lag as it tracks the selected direction to center it's field-of-view on the target.
Its right-arm policy achieves
\GalbotSuccessRate\% success on the same 2,000 cached trials used for
Rizon--Sharpa.

SO-101 uses grasp-gated oracle supervision to learn to switch gaze from a numbered
vial to its matching goal after grasping. Success requires the correctly
numbered slot, upright seating, release, and a stability hold.
The learned policy achieves
91.4\% success over 512 phase-balanced episodes from cached training reset
states. Both extensions are currently evaluated in simulation only
(\supplementname~\siref{app:embodiments}).

\section{Discussion and conclusion}
\label{sec:conclusion}
While here we explore simple table-top dexterous manipulation tasks, the approach is generic and holds general promise across
different problems in robotics. The primary limitation of this work is thus its limited application to dexterous manipulation, which can be addressed in future work.
The other main limitation is our current reliance on oracle-supervised vision policy training. In testing, we found that pure PPO of the vision policy
led to inconsistent performance, and struggled to assign credit to good fixations, while oracle distillation was a simple and effective alternative and also
worked in combination with vision-policy PPO.
Better unsupervised or reward-driven vision policies can likely be trained with greater scale, with multiple
tasks providing stronger constraint on the emergent vision policy. Moreover, 3D world modeling and visual exploration
objectives may guide the development of more generic vision policies that can rapidly be adapted to downstream tasks.

To conclude, we introduce a novel solution for foveated rendering and perception for dexterous manipulation using direct-from-perception reinforcement learning (RL), which provides large computational savings compared to uniform vision, and enables scaling up RL with more parallel environments and higher throughput. This leads to superior training performance, and strong generalization in zero-shot sim2real.
\clearpage

\section{Code Availability}
We extended \href{https://github.com/nblauch/fovi}{\texttt{fovi}} to
support foveated ray sampling in spherical coordinates and projection
through calibrated fisheye lenses.
The \href{https://isaac-sim.github.io/IsaacLab/main/source/experimental-features/foveated_camera.html}{\texttt{FoveatedCamera}}
sensor is available in Isaac Lab 3.1 and later.
The Rizon--Sharpa and Galbot workflows use
\href{https://github.com/NVlabs/Dex}{\texttt{Dex}},
\href{https://github.com/NVlabs/DexRL}{\texttt{DexRL}} and
\href{https://github.com/NVlabs/Fabrics}{\texttt{Fabrics}}.
We plan to release these workflows, the SO-101 active gaze example in
\texttt{isaaclab\_demos}, and the vision encoder checkpoint they share.

\section{LLM Usage Statement}
LLM-based coding agents (e.g. Codex, Claude Code) were used collaboratively at most stages of the research project
culminating in this paper. This includes discussing research ideas, writing code, launching experiments,
monitoring training runs, analyzing experimental data, assisting in code review, and drafting figures and text.
Code, figures, and text were all manually edited through a combination of human-agent iteration and human-only manual intervention.
The authors acknowledge that LLMs are tools, and accept full responsibility for the contents of the paper.

\onecolumn
  \begin{center}
    {\Large\bfseries Appendix}
  \end{center}
  \appendix
\setcounter{figure}{0}
\renewcommand{\thefigure}{S\arabic{figure}}
\renewcommand{\theHfigure}{supp.\arabic{figure}}
\setcounter{table}{0}
\renewcommand{\thetable}{S\arabic{table}}
\renewcommand{\theHtable}{supp.\arabic{table}}

\section{Rendering and camera implementation}
\label{app:details}

\subsection{Sampling grid and representational manifold.}
Let $r$ denote visual eccentricity, $\theta$ polar angle, and $w$ the
integrated cortical magnification function (CMF):
\begin{equation}
 M(r)=\frac{1}{r+a},\qquad
 w(r)=\int_0^r M(t)\,dt=\log\!\left(1 + r/a \right).
 \label{eq:cmf}
\end{equation}
For maximum eccentricity $r_{\max}$, define $k_a=1/w(r_{\max})$ and
normalized cortical radius $\bar w(r)=k_a w(r)$.
We place an $N\times N$ Cartesian lattice in this normalized
representational plane: $\mathbf{c}_{ij}=(\xi_i,\xi_j)$, with
$\xi_i=-1+(2i+1)/N$, $i\in\{0,\ldots,N-1\}$.
At each grid point, $\bar w=\|\mathbf{c}_{ij}\|_2$ and
$\theta=\operatorname{atan2}(c_y,c_x)$ give the visual sampling location
\begin{equation}
 r(\bar w)=a\left[\exp(\bar w/k_a)-1\right],\qquad
 (x,y)=r(\bar w)(\cos\theta,\sin\theta).
 \label{eq:warp}
\end{equation}
The circular receptive field retains $\bar w\leq1$, equivalently
$r\leq r_{\max}$; square-grid corners are masked to zero. Thus $N$ specifies
the full image side, including padding. Both $r$ and the positive CMF
parameter $a$ are in degrees; smaller $a$ yields stronger foveation.
The code's normalized visual coordinates are $\mathbf{s}=(x,y)/r_{\max}$.
While this particular instantiation of foveation does introduce some warping
of the sampling grid,
in contrast to locally isotropic methods such as FOVI \texttt{isotropic}, its native 2D representational
manifold supports higher-quality rendering via the Omniverse RTX renderer, for reasons
described below, so it is adopted here.
Simpler ray tracing applications such as Newton's Warp-based Renderer \citep{the_newton_contributors_newton_2025} -- available in IsaacLab -- can easily substitute the \texttt{isotropic} method with the same code (and a similar change to the vision encoder),
since a 2D manifold is not generally required for post-processing (e.g. anti-aliasing), which can
be handled by kNN pooling and convolution operations \citep{blauch_fovi_2026}.
In practice, we found minimal advantage to using the \texttt{isotropic} mode, but its
biological plausibility and less compressed peripheral receptive fields make it of interest
to future work, especially when peripheral vision is needed beyond simple target selection.

\subsection{From image sampling to spherical rays.}
For a calibrated fisheye camera, we interpret $r$ as angular eccentricity.
Each valid sample defines the unit ray
\begin{equation}
 \mathbf{d}(\mathbf{c})=
 (\sin r\cos\theta,\;-\sin r\sin\theta,\;\cos r)^\top,
 \label{eq:ray}
\end{equation}
in an image-camera frame with $x$ right, $y$ down and $z$ forward; the
central ray is $(0,0,1)^\top$. Angles in these equations are in radians.
The retinal field $2r_{\max}$ is obtained by unprojecting the endpoints and
center of a centered window along the calibrated image's short side and
summing the two angular half-spans. A configurable window fraction $\eta$ controls
its size. For a centered ideal equidistant camera with focal length $f$ in
pixels, this reduces to $2r_{\max}=\eta\min(H,W)/f$.
For Rizon--Sharpa, we use $\eta=1$ and specify $a$ directly in degrees
in Isaac Lab's \texttt{FoveatedCamera}.

The grid is fixed in fixation-centered angular coordinates; its sampling
positions in the source image depend on fixation. Let $\Pi$ denote the
calibrated direction-to-pixel projection and $\mathbf{v}_t$ the unit gaze
direction. The pan--tilt rotation $R_t$ aligns the retinal central ray
with $\mathbf{v}_t$ according to
\begin{equation}
 R_t(0,0,1)^\top=\mathbf{v}_t,\qquad
 \mathbf{p}_{ij,t}=\Pi(R_t\mathbf{d}_{ij}).
 \label{eq:calibrated-sampling}
\end{equation}
This fixation-dependent mapping is necessary even for an ideal equidistant
fisheye. Its image radius is proportional to angle about the camera's
\emph{optical axis}, whereas $r$ describes angle about the current
\emph{gaze direction}. The lens calibration remains fixed: only the source sampling
positions and their visibility are recomputed as fixation changes.

\subsection{Software gaze with a fixed fisheye camera.}
At deployment, we precompute the fixation-centered retinal rays
$\mathbf{d}_{ij}$. Given the policy's gaze state $\mathbf z_t$, we recover
tilt and pan as $(\tau_t,\psi_t)=r_{\max}\mathbf z_t$ and construct the
corresponding rotation $R_t$. We rotate each retinal ray and project it
through the calibrated fisheye model according to
Eq.~\eqref{eq:calibrated-sampling}, yielding a fixation-dependent sampling
grid in the full-resolution camera image. We sample the nearest pixel
at each valid location and set invalid samples to zero.

During training, we instead trace these directions from the same optical
center: for physical camera pose $(R_C,\mathbf{o}_C)$, a sample ray is
$\mathbf{x}(\ell)=\mathbf{o}_C+\ell R_C R_t\mathbf{d}_{ij}$, $\ell\geq0$.
This renders the foveated grid directly without first producing a dense
fisheye image. The physical camera pose is unchanged by gaze commands;
only the virtual sampling orientation changes. A sample is retained only
if it belongs to the retinal disc and its projection is within the source
image, the calibrated angular domain, and any specified image circle.
These checks preserve the visibility constraints of the fixed camera.
Direct rendering and source-image sampling share ray geometry, although
their reconstruction and interpolation operations differ. The renderer uses
\href{https://www.nvidia.com/en-us/technologies/rtx/}{NVIDIA RTX}, NVIDIA's
ray-tracing rendering technology; it still renders rectangular padding and
masks invalid samples afterward.

\subsection{Omniverse RTX implementation.}
We attach the \texttt{OmniLensDistortionLutAPI} schema to each rendering
camera and select the \texttt{lut} lens model. Two precomputed lookup
table (LUT) textures define its generalized projection. They are stored in
\href{https://openexr.com/en/latest/}{OpenEXR (EXR)}, a high-dynamic-range
image format supporting floating-point channels. The red, green, and blue
(RGB) channels of the direction texture store one canonical ray per native
grid texel, in RTX's $x$-right, $y$-up, $z$-backward frame. The red and green
(RG) channels of the exit texture map octahedrally encoded
directions back to texture coordinates by analytically inverting the angular
mapping and CMF warp. This supplies both pixel-to-ray and ray-to-image
correspondence. The textures remain fixed as gaze changes: the virtual
rendering-camera orientation rotates the canonical ray bundle. RTX returns
an image at the native render-grid dimensions; masking and a fixed
transpose/flip publish the upright $N\times N$ sensor image without an
irregular nearest-sample gather.
We use one sample per retinal grid location without additional pooling.

\subsection{Camera actions and idealized control.}
We express tilt and pan in
retinal radii, $\mathbf z_t=(\tau_t,\psi_t)/r_{\max}$, starting on
the optical axis, $\mathbf z_0=\mathbf 0$. We update gaze once per
four-step action chunk (15\,Hz), at the first control step, and hold
it fixed for the remaining three steps.
\begin{equation}
 \mathbf b_t=\mathbf z_t+\clip(\mathbf u_t,-1,1),\qquad
 \mathbf z_{t+1}=\frac{\mathbf b_t}{\max(1,\|\mathbf b_t\|_2/1.5)}.
 \label{eq:angular-action}
\end{equation}
The look-at teacher converts the target object's position in the camera
frame to a desired gaze $\mathbf z_t^*$ and supplies the label
$\clip(\mathbf z_t^*-\mathbf z_t,-1,1)$ when the target projects inside
the calibrated view and $\|\mathbf z_t^*\|_2\leq1.5$.

\paragraph{Calibration, gaze rotation and control conventions.}
For eccentricity $r$ about the camera optical axis, the ideal equidistant
lens has image radius $r_{\mathrm{img}}=fr$. Calibration also supports
$D(r)=r(1+k_1r^2+k_2r^4+k_3r^6+k_4r^8)$,
followed by per-axis focal scales and principal-point offsets. Inversion is
iterative, with a reprojection check. For fixation direction
$\mathbf{v}=(v_x,v_y,v_z)^\top$ in the image-camera frame, the stored
tilt $\tau$ and pan $\psi$ are
\begin{equation}
 \tau=-\operatorname{atan2}\!\left(v_y,\sqrt{v_x^2+v_z^2}\right),\qquad
 \psi=-\operatorname{atan2}(v_x,v_z),\qquad
 R_t=R_y(-\psi)R_x(\tau).
\end{equation}
Positive tilt looks upward and positive pan leftward, with no independent
torsion. Mount roll supplies a fixed basis change for rays and gaze rotation.
Visibility is evaluated per ray even
when the gaze direction falls outside the source image.

\paragraph{LUT construction and indexing.}
The direction texture has side $N_{\mathrm{render}}=N$, with texel centers
$((j+1/2)/N_{\mathrm{render}},(i+1/2)/N_{\mathrm{render}})$. Canonical samples use native $x$ as the first
grid axis and $y$ as the second. The exit map therefore stores
$(u,v)=((c_y+1)/2,(c_x+1)/2)$. Transposition and vertical flipping yield the
public image without resampling.

Inverse-texture texel centers decode octahedrally into RTX-frame directions.
After undoing mount roll, eccentricity and azimuth determine
$\mathbf{c}=\bar w(r)(\cos\theta,\sin\theta)$ using Eq.~\eqref{eq:cmf} and the
padding inverse below. Out-of-domain directions map to $(-1,-1)$.
The default exit-texture side is $N_{\mathrm{exit}}=\max(128,4N_{\mathrm{render}})$, with an optional
override. Both textures use 32-bit floating-point channels, authored as
\texttt{rayEnterDirectionTexture} and \texttt{rayExitPositionTexture}
under \texttt{omni:lensdistortion:lut:}.
The analytic inverse is sampled onto a finite texture. The projection roles
follow NVIDIA's
\href{https://docs.omniverse.nvidia.com/materials-and-rendering/latest/cameras.html#omnilensdistortionlutapi}{generalized-camera specification}.

\paragraph{Boundary padding and visibility.}
For square-grid corners outside the retinal disc, a smooth angular
continuation prevents rays from wrapping around the sphere. At unbounded
normalized visual radius $q=\|\mathbf{s}\|_2>1$,
\begin{equation}
 r_{\mathrm{pad}}(q)=r_{\max}+
 \frac{(\pi-r_{\max})(q-1)r_{\max}}
      {(\pi-r_{\max})+(q-1)r_{\max}},
\end{equation}
which approaches $\pi$ monotonically. Within the disc, $r=q r_{\max}$ is
unchanged. The exit map applies the matching inverse continuation.
Circular and calibrated source-camera masks are applied after rendering.
Rendering cost therefore includes padding and samples removed by source
visibility.

\section{Task, policy, and experimental protocol}
\label{app:experimental-protocol}

\subsection{Task details.}
\label{sec:clutter-task}
Instructions identify the target by shape or category, without color cues,
numbered goals, or spatial descriptions. The goal is fixed above the
table, and grasp gating is disabled.

\subsection{Geometric fabrics as a guiding policy medium.}
\label{sec:fabric-control}
We place a geometric fabric between the learned motor policy and joint
control, using its reactive dynamics as a safe guiding medium for policy
learning~\citep{van_wyk_geometric_2024,lum_dextrah-g_2024}.
Following the notation of ADEPT~\citep{lee_adept_2026}, let
$\mathbf{q}_f,\dot{\mathbf{q}}_f\in\mathbb{R}^{29}$ denote the internal
fabric position and velocity for the seven arm and 22 hand joints. The
fabric evolves according to
\begin{equation}
\mathbf{M}_f(\mathbf{q}_f,\dot{\mathbf{q}}_f)\ddot{\mathbf{q}}_f
+\mathbf{f}_f(\mathbf{q}_f,\dot{\mathbf{q}}_f)
+\mathbf{f}_{\pi}(\mathbf{a}_t)=\mathbf{0},
\label{eq:fabric-dynamics}
\end{equation}
where $\mathbf{M}_f$ is the root-space metric, $\mathbf{f}_f$ collects
the nominal geometric, repulsion, and dissipative terms, and
$\mathbf{f}_{\pi}$ denotes policy-driven attraction, with its dependence
on the fabric state implicit.

\paragraph{Palm-pose and hand-synergy actions.}
Our action space commands an absolute palm-pose target and
a hand-designed grasp synergy with joint residuals. Each motor action is
$\mathbf{a}_t=[\mathbf{a}^{p}_t;\mathbf{a}^{r}_t;a^{c}_t]
\in[-1,1]^{29}$, with six palm coordinates, 22 residual coordinates, and
one closure coordinate. After clipping to this interval, the decoder uses
\begin{align}
\mathbf{x}^{p,*}_t
&=\boldsymbol{\ell}^{p}
+\tfrac12(\mathbf{a}^{p}_t+\mathbf{1})\odot
(\mathbf{u}^{p}-\boldsymbol{\ell}^{p}),
\label{eq:fabric-palm-target}\\
\mathbf{q}^{h,*}_t
&=\mathbf{q}^{h}_{\mathrm{open}}+0.26\,\mathbf{a}^{r}_t
+\tfrac12(a^{c}_t+1)
(\mathbf{q}^{h}_{\mathrm{closed}}-\mathbf{q}^{h}_{\mathrm{open}}).
\label{eq:fabric-hand-target}
\end{align}
Here $\mathbf{x}^{p,*}_t$ contains translation and ZYX Euler angles in the
robot-base frame, bounded by the configured palm workspace
$[\boldsymbol{\ell}^{p},\mathbf{u}^{p}]$; hand residuals are in radians.
The synergy continuously interpolates between the configured open and
closed hand poses, while the residuals permit independent finger
adjustments. The fabric converts the palm target into seven rigidly
attached control-point targets and attracts the hand joints toward
$\mathbf{q}^{h,*}_t$.

\paragraph{Reactive guidance and execution.}
Attractor, collision, and joint-limit terms act through their respective
task maps and are pulled back into the shared joint configuration space.
Body-sphere repulsion discourages specified self-collisions and collisions
with the modeled table, workspace boundaries, and camera obstacles;
joint-limit repulsion, postural terms, damping, and speed regulation shape
the resulting motion. This guidance depends on the configured collision
geometry and accurate low-level tracking; it does not certify avoidance
of unmodeled contacts.
At each control step, a displacement integrator advances the fabric's
internal state, and its joint position and scaled velocity become the
low-level controller targets. Four-step action chunks supply successive
motor targets; the fabric continues to run for every control step. The
same fabric interface is used in simulation and deployment, and the two
gaze coordinates of active models are controlled separately.

\subsection{Training implementation and objectives.}
\label{sec:ablation-training}
Rollout horizons and recurrent sequences contain 24 control steps, or six
policy decisions. Actor and critic minibatches each contain $6E$ decisions,
where $E$ is the per-GPU environment count; microbatches contain complete
recurrent sequences. Training uses bfloat16 mixed precision and seeds 43,
47, and 51. The one-object experiment uses eight GPUs and the same per-GPU
allocations, with placements sampled from the clutter task's five-slot
layout. Reported throughput excludes startup, evaluation, and checkpoint
overhead.

Dense rewards encourage hand-to-object approach and object-to-goal motion,
with annealed lift shaping, finger-posture regularization, and a random
network distillation (RND) exploration bonus. A separate recurrent critic
receives clean robot state, forces and torques, target and clutter states,
the goal, hand--object distances, and controller state. Its values supply
the baseline for generalized advantage estimation. An actor-side value
head receives auxiliary return regression but does not supply this baseline.

\section{Domain randomization and curriculum}
\label{app:adr}
All visual variants share the settings in
Tables~\ref{tab:adr-schedules}--\ref{tab:adr-fixed-ranges}.
ADR increments its level $\ell$ when global success-region occupancy
exceeds 40\% for five consecutive control steps, followed by a synchronized
environment reset. Evaluation uses the current level and does not suspend
advancement. Joint dynamics are sampled uniformly and independently per
environment and joint at reset and on level increases. Multipliers apply
to the robot asset's nominal coefficients.

\begin{table}[htbp]
  \centering
  \small
  \begin{tabular}{@{}p{0.56\linewidth}cc@{}}
    \toprule
    Parameter & Level 0 & Level 50 \\
    \midrule
    Joint reset position perturbation (rad) & $0$ & $[-0.35,0.35]$ \\
    Joint reset velocity perturbation (rad/s) & $0$ & $[-1,1]$ \\
    Actor joint-position noise: maximum half-width (rad)
      & $0$ & $0.08$ \\
    Actor joint-position bias: maximum magnitude (rad)
      & $0$ & $0.04$ \\
    Joint stiffness multiplier & $1$ & $[0.5,2]$ \\
    Joint damping multiplier & $1$ & $[0.5,2]$ \\
    Joint friction multiplier & $0$ & $[0,5]$ \\
    Joint armature multiplier & $0.01$ & $[0.01,1]$ \\
    \midrule
    Arm attractor speed-cap multiplier & $1$ & $0.5$ \\
    Finger-curl regularization weight & $0.01$ & $0.005$ \\
    Object-to-goal reward sharpness & $15$ & $20$ \\
    Lift reward weight & $5$ & $0$ \\
    \bottomrule
  \end{tabular}
  \caption{\textbf{ADR schedules for the reported training runs.}
  Upper block: randomization ranges and bounds on episode-specific noise
  and bias. Lower block: deterministic curriculum settings.
  Endpoints interpolate linearly with $\alpha=\ell/50$, except that the
  arm attractor speed-cap multiplier is $2^{-\alpha}$.}
  \label{tab:adr-schedules}

\end{table}

Actor joint-position and pan--tilt noise use episode-specific amplitudes
and a shared persistent bias; critic inputs remain clean.
Actor joint-velocity and gaze-velocity inputs are disabled.

\paragraph{Appearance curriculum.}
The available table-texture set grows approximately linearly from one
texture at level zero to the full collection at level 50. The ranges in
Table~\ref{tab:adr-fixed-ranges} are present from level zero. Object
identities and scales remain fixed within each environment.

\paragraph{Lighting and laboratory backgrounds.}
At reset, environments sample one of four laboratory panoramas and ceiling,
sky, and sunlight illumination. Ceiling emitters independently switch off
with probability 0.15; sunlight with probability 0.25. Closed shades disable
sky and sunlight. Background brightness and tint follow the illumination;
both remain fixed throughout each episode.

\begin{table}[htbp]
  \centering
  \small
  \begin{tabular}{@{}p{0.35\linewidth}p{0.37\linewidth}p{0.21\linewidth}@{}}
    \toprule
    Parameter & Distribution or range & Resampling \\
    \midrule
    Camera translation, each axis & $\mathcal U(-0.03,0.03)$\,m & Episode reset \\
    Camera rotation, each Euler component & $\mathcal U(-2,2)$ degrees & Episode reset \\
    Clutter layout yaw; each object's yaw & $\mathcal U(0,360)$ degrees & Episode reset \\
    Clutter layout jitter, each horizontal axis & $\mathcal U(-0.01,0.01)$\,m & Episode reset \\
    Table translation, each axis & $\mathcal U(-0.05,0.05)$\,m & Construction only \\
    Table yaw & $\mathcal U(-5,5)$ degrees & Construction only \\
    Table RGB tint & $[0.3,0.6]\times[0.2,0.4]\times[0.1,0.2]$ & Episode reset \\
    Table roughness; specular & $[0.3,0.9]$; $[0,1]$ & Episode reset \\
    Table texture rotation & $\mathcal U(0,360)$ degrees & Episode reset \\
    Robot roughness; metallic; specular & $[0.2,1]$; $[0,0.8]$; $[0,1]$ & Episode reset \\
    Ceiling-light brightness multiplier & $[0.08,1]$ of nominal intensity & Episode reset, per light \\
    Ceiling-light color temperature & $[3900,4700]$\,K & Episode reset, shared by three lights \\
    Sky intensity & $[300,1100]$ & Episode reset \\
    Sun azimuth; elevation & $[-50,50]$; $[12,65]$ degrees & Episode reset \\
    Sun intensity & $[1000,6000]$ & Episode reset \\
    \bottomrule
  \end{tabular}
  \caption{\textbf{Level-independent randomization.}
  Numeric intervals denote uniform sampling. Light intensities use renderer
  authoring units. Lighting draws are independent across environments, with
  a shared ceiling color temperature within each environment.}
  \label{tab:adr-fixed-ranges}
\end{table}

\section{Additional experimental results}
\subsection{Five-object results across all seeds}
\label{app:v5-all-seeds}
\begin{figure}[htbp]
  \centering
  \captionsetup{font=small}
  \renewcommand{\thesubfigure}{\Alph{subfigure}}
  \captionsetup[subfigure]{labelformat=simple,labelsep=space,labelfont=bf,
    font=normalsize,justification=raggedright,singlelinecheck=false,
    position=top,skip=4pt}
  \begin{subfigure}{\linewidth}
  \caption{Learning by individual seed}
  \centering\footnotesize
  \setlength{\tabcolsep}{5pt}
  \begin{tabular}{@{}lccccc@{}}
    \toprule
    Configuration & Seed & \shortstack{Observed\\(hours)}
    & \shortstack{Best ISR\\at ADR 50 (\%)}
    & \shortstack{To ADR 50\\(hours)} & \shortstack{To Best\\(hours)} \\
    \midrule
    \VFiveIndividualRows
    \bottomrule
  \end{tabular}
  \end{subfigure}
  \par\medskip
  \begin{subfigure}[t]{0.49\linewidth}
  \caption{Time in success region}
  \includegraphics[width=\linewidth]{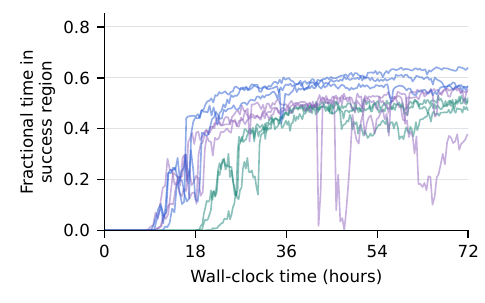}
  \end{subfigure}\hfill
  \begin{subfigure}[t]{0.49\linewidth}
  \caption{ADR level}
  \includegraphics[width=\linewidth]{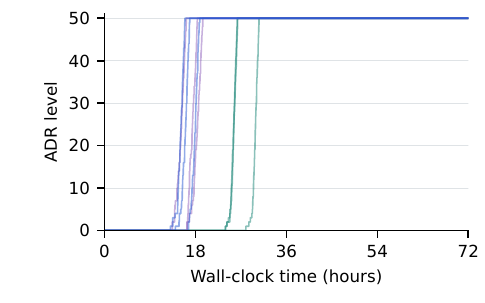}
  \end{subfigure}
  \par\smallskip
  \includegraphics[width=0.85\linewidth]{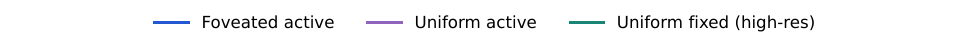}
  \caption{\textbf{Individual seeds with five objects and eight GPUs.}
  Each line represents one seed; seeds of the same model share color and
  line style, with opacity 0.5 and half the main plot's line width.
  Post-hoc early stopping selects each seed's highest recorded evaluation
  ISR at ADR~50 within the first \VFiveClutterHours{} hours; ``To Best'' gives that evaluation's
  elapsed wall time. ``To ADR 50'' reports its first recorded attainment.
  ``Observed'' reports available coverage within the
  analysis window, including interruptions. Curves and table statistics
  use the same \VFiveClutterHours-hour limit.}
  \label{fig:ablation-all-seeds-overview}
\end{figure}

Figure~\ref{fig:ablation-all-seeds-overview} exposes the individual seeds
underlying the main comparison. All nine runs reach ADR level 50 within
the shared window. Individual trajectories still vary substantially;
the three-seed range in the main figure should not be interpreted as a
precise estimate of population uncertainty.
Across configurations, an aggregate endpoint is reported only when all
three seeds have an evaluation at ADR~50 within the analysis window.

\clearpage
\subsection{One-object results across all seeds}
\label{app:v5-one-object}
Removing distractors reduces both visual discrimination and physical
clutter. All nine runs complete the curriculum, and the fixed
high-resolution model achieves the highest mean post-hoc selected ISR. Thus the
cluttered-task advantage of foveation does not imply a uniform ranking
across task complexity. Per-GPU allocations are unchanged from the
five-object experiment.

\begin{figure}[htbp]
  \centering
  \captionsetup{font=small}
  \renewcommand{\thesubfigure}{\Alph{subfigure}}
  \captionsetup[subfigure]{labelformat=simple,labelsep=space,labelfont=bf,
    font=normalsize,justification=raggedright,singlelinecheck=false,
    position=top,skip=4pt}
  \begin{subfigure}{\linewidth}
  \caption{Learning by individual seed}
  \centering\footnotesize
  \setlength{\tabcolsep}{5pt}
  \begin{tabular}{@{}lccccc@{}}
    \toprule
    Configuration & Seed & \shortstack{Observed\\(hours)}
    & \shortstack{Best ISR\\at ADR 50 (\%)}
    & \shortstack{To ADR 50\\(hours)} & \shortstack{To Best\\(hours)} \\
    \midrule
    \VFiveOneIndividualRows
    \bottomrule
  \end{tabular}
  \end{subfigure}
  \par\medskip
  \begin{subfigure}[t]{0.49\linewidth}
  \caption{Time in success region: mean and range}
  \includegraphics[width=\linewidth]{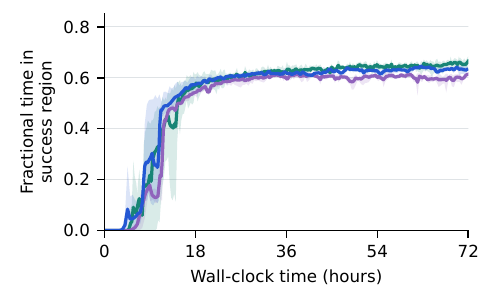}
  \end{subfigure}\hfill
  \begin{subfigure}[t]{0.49\linewidth}
  \caption{ADR level: mean and range}
  \includegraphics[width=\linewidth]{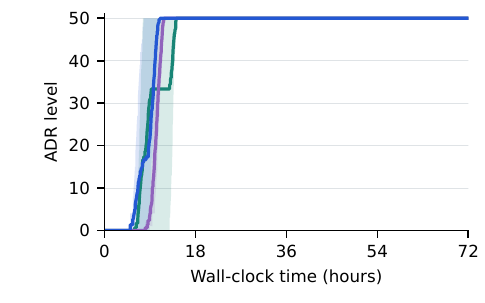}
  \end{subfigure}
  \par\medskip
  \begin{subfigure}[t]{0.49\linewidth}
  \caption{Time in success region: individual seeds}
  \includegraphics[width=\linewidth]{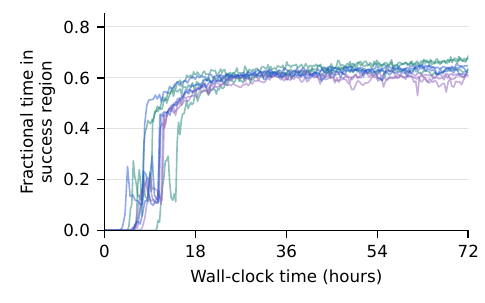}
  \end{subfigure}\hfill
  \begin{subfigure}[t]{0.49\linewidth}
  \caption{ADR level: individual seeds}
  \includegraphics[width=\linewidth]{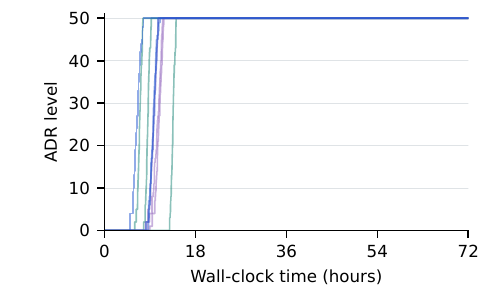}
  \end{subfigure}
  \par\smallskip
  \includegraphics[width=0.85\linewidth]{figures/legend.pdf}
  \caption{\textbf{One-object learning on eight GPUs.}
  The common plotting window is \VFiveOneHours{} hours. Table ISR uses each
  seed's post-hoc maximum at ADR~50 within this window. Other table conventions
  match Figure~\ref{fig:ablation-all-seeds-overview}. B--C show equal-weight
  means and full ranges over three seeds; D--E show each seed separately.
  Evaluation follows the run's current ADR level. All models reach level
  50 in every seed within this window.}
  \label{fig:ablation-one-object-individual-overview}
\end{figure}

\clearpage
\section{Sim2real transfer}
\label{app:sim2real}
We deploy a foveated policy on the real robot using a fixed Basler Dart
camera with a Commonlands CIL926 equidistance fisheye lens. The camera
streams at 60\,Hz and $1920\times1200$ pixels, with a calibrated field of view
of approximately $155.2^\circ$ horizontally and $96.7^\circ$ vertically.
The foveated input has a $96.7^\circ$ circular field of view centered on gaze;
samples outside the source-camera bounds are masked.
Optimized sampling kernels
extract the foveated input directly from the full-resolution image,
using the calibrated projection to sample the same visual directions as
the virtual camera. No physical gaze motion is required.

\paragraph{Five-object, three-shoe benchmark.}
The benchmark grid described in Section~\mainref{sec:robot-transfer} fits a circle
centered in the usable tabletop between the camera-side Fabric collision
wall and the opposite table edge, with a 5\,cm clearance for object origins.
The shoes have parallel 75-degree headings in the fisheye table view.
For convenient physical trial ordering, one object moves to an empty site
and the target changes between successive trials. All models use the same
2,000 planned simulation trials, balanced across the five targets; the first
50 match the robot evaluation.

We use the final checkpoints from the completed eight-GPU runs: seed 51 for
foveated active and uniform active, and seed 47 for uniform fixed
high-resolution perception. Each model uses identical weights in simulation
and deployment. Simulation uses PhysX/Isaac RTX at ADR level 50, with planned
object poses and targets replacing random layouts; other physics and visual
randomization remain enabled. In addition to the success and wrong-object
criteria in the main text, workspace and environment termination conditions
remain active, with no additional reset for dropping a previously lifted
target. Physical outcomes are labeled from recordings, excluding invalid or
superseded attempts; all retained trials have completed ratings.

\begin{figure}[p]
  \centering
  \begin{tabular}{@{}c@{\hspace{0.02\linewidth}}c@{}}
    \textbf{Simulated deployment} & \textbf{Real robot} \\[3pt]
    \multicolumn{2}{c}{\textbf{Sneaker --- trial 4}} \\
    \includegraphics[width=0.49\linewidth]{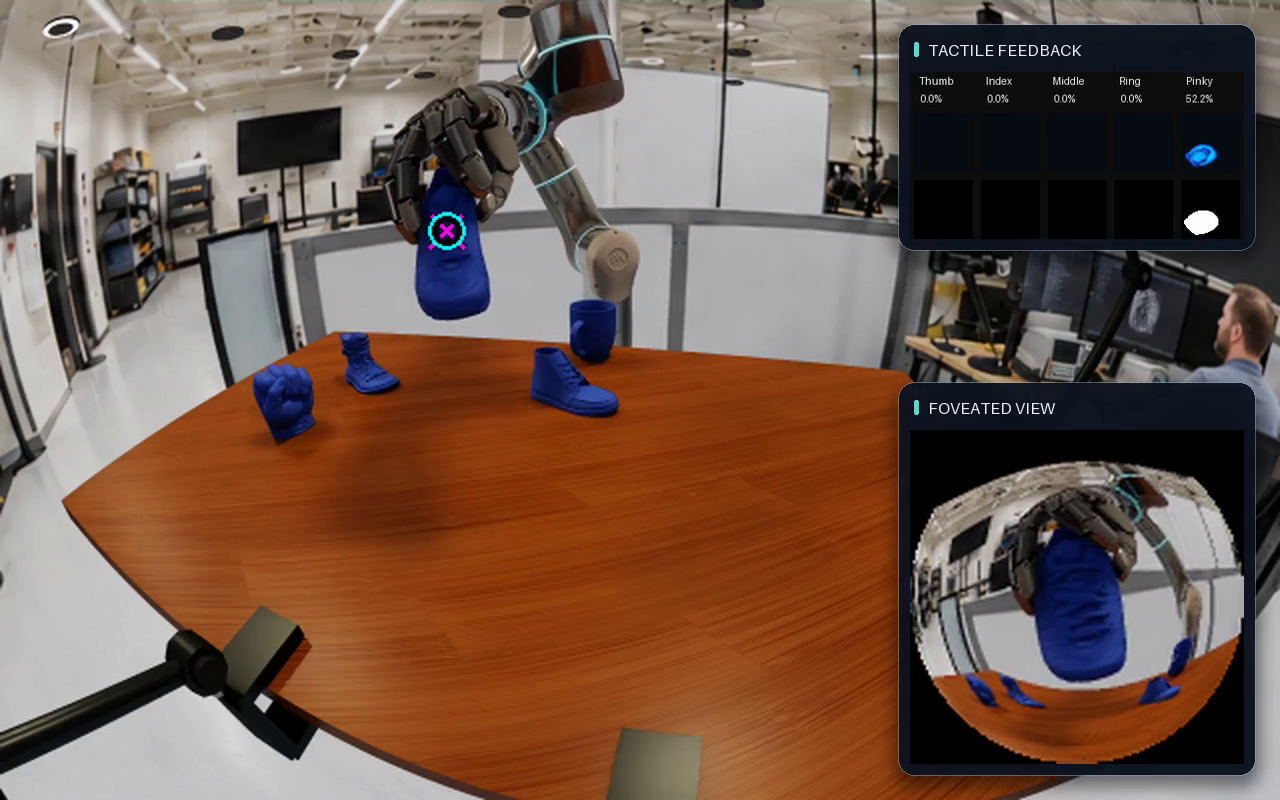} &
    \includegraphics[width=0.49\linewidth]{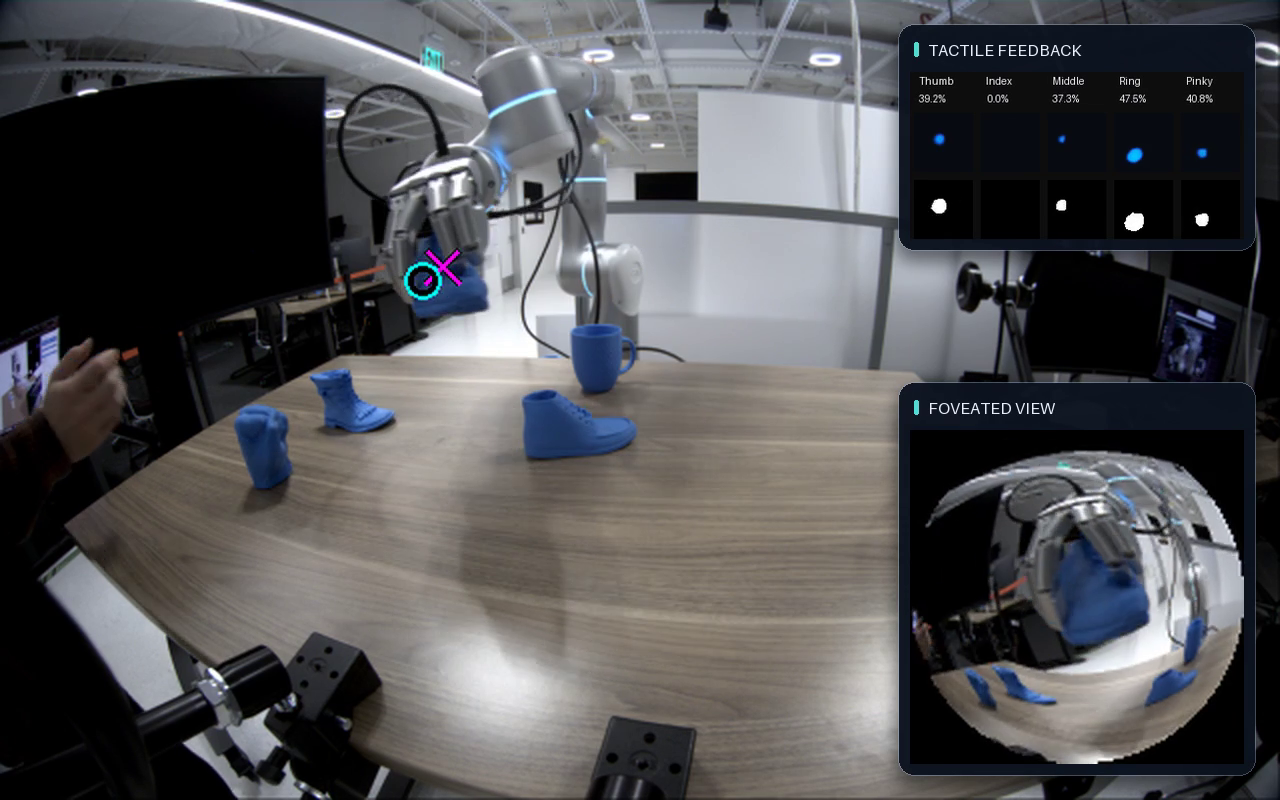} \\[7pt]
    \multicolumn{2}{c}{\textbf{Boot --- trial 5}} \\
    \includegraphics[width=0.49\linewidth]{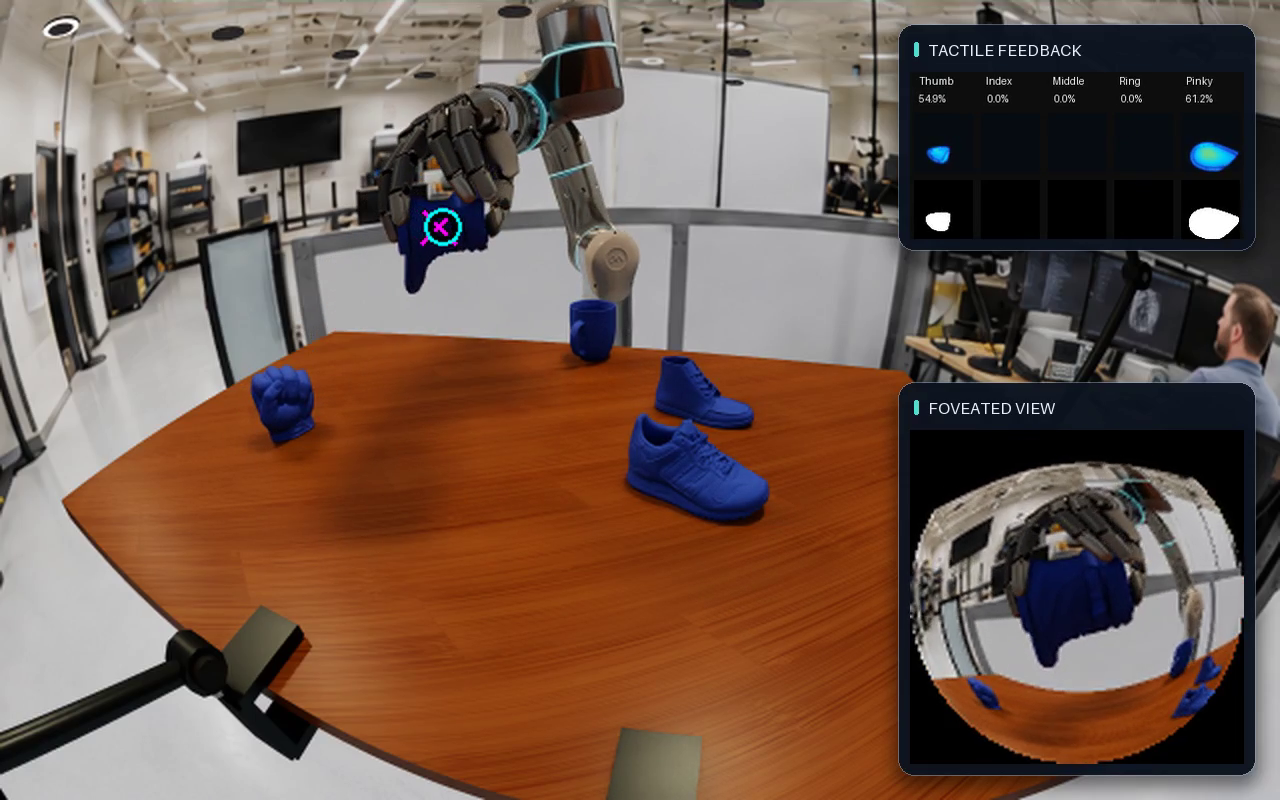} &
    \includegraphics[width=0.49\linewidth]{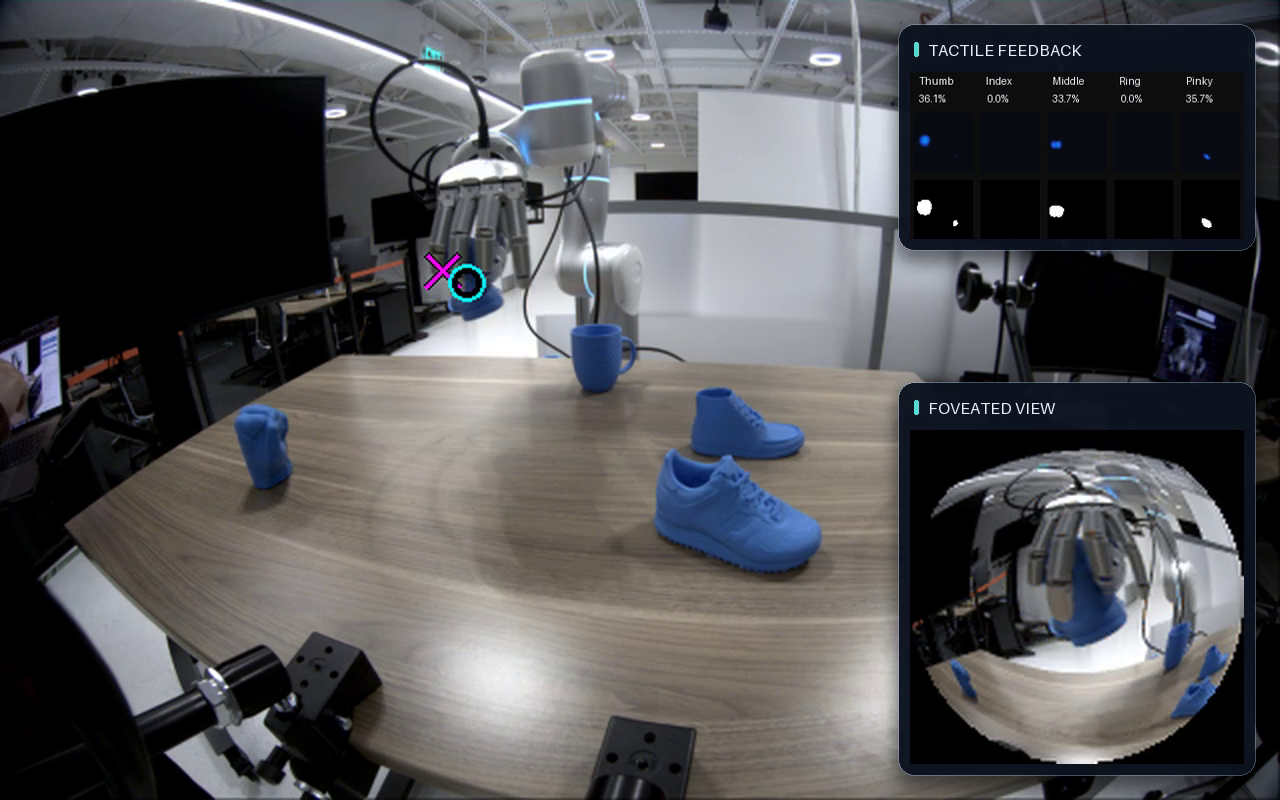} \\[7pt]
    \multicolumn{2}{c}{\textbf{Classy laced boot --- trial 1}} \\
    \includegraphics[width=0.49\linewidth]{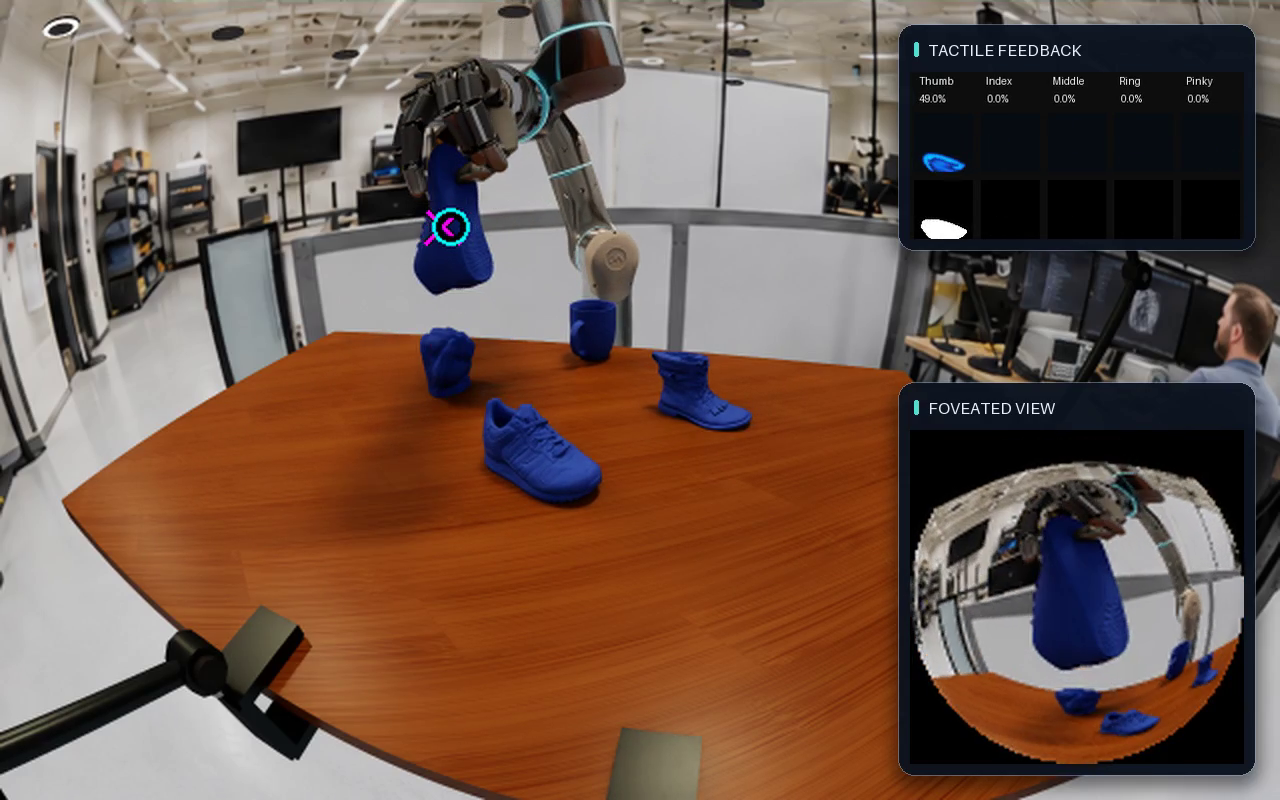} &
    \includegraphics[width=0.49\linewidth]{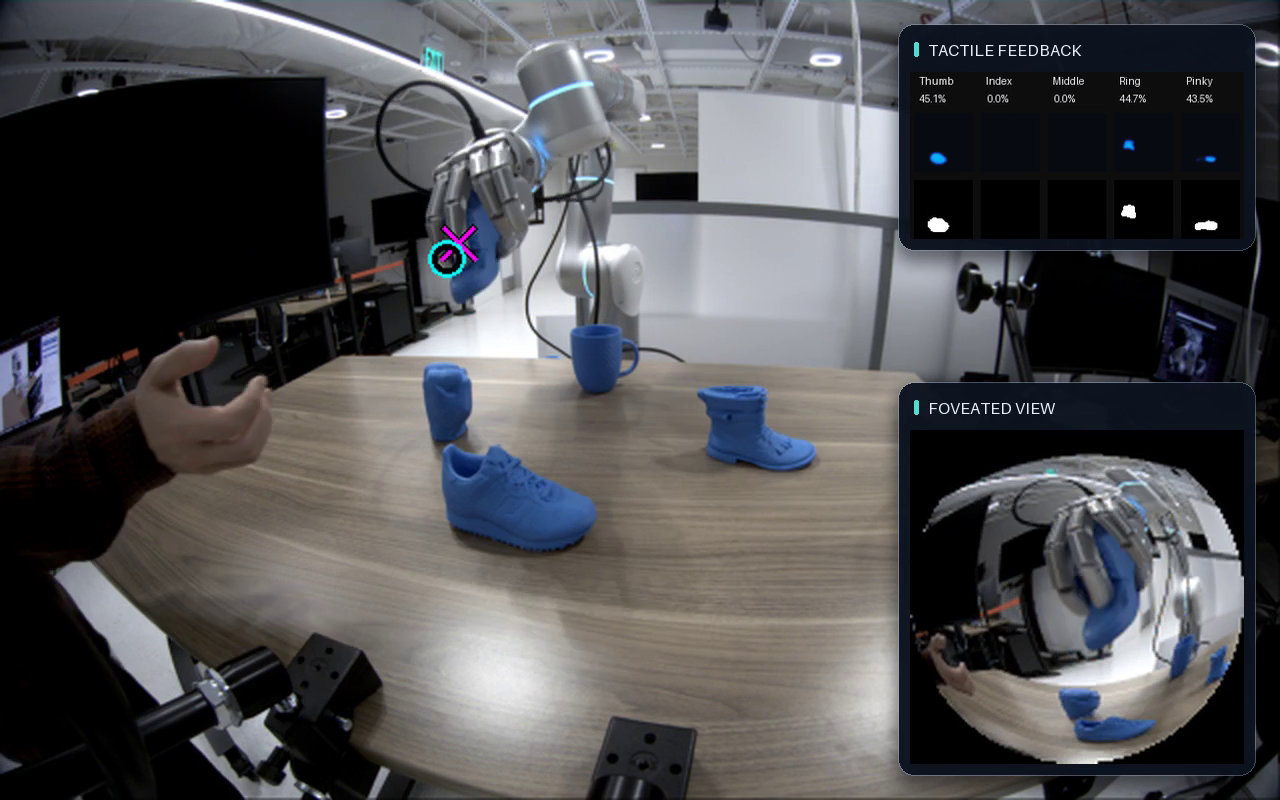}
  \end{tabular}
  \caption{\textbf{Simulated deployment and robot views of the benchmark layouts.}
  Each row uses the same planned object arrangement, target instruction,
  and foveated active checkpoint in both domains. The simulated deployments
  are illustrative reruns, not the scored simulation trajectories.
  Both columns remove only the instruction header and retain the camera,
  tactile, and foveated views. Cyan and magenta markers
  indicate fixation and auxiliary target-position prediction, respectively.
  Frames show selected grasp/lift moments at independent video times;
  matching the trial plan does not imply identical nuisance conditions
  or manipulation trajectories.}
  \label{fig:sim2real-comparison}
\end{figure}

\paragraph{Matched deployment views.}
Figure~\ref{fig:sim2real-comparison} pairs physical evaluation recordings
with simulated deployments of the evaluated foveated active checkpoint.
The robot uses 3D-printed VisDex objects \citep{chen_visual_2023}; both
dashboards show the full fisheye camera, tactile feedback, and software-foveated
policy input \citep{yi_viser_2025}. These illustrative simulated deployments
use fixed full-camera rendering and software foveation, and are separate
from the training-style simulation trials scored in
Figure~\mainref{fig:swaps-success}D.

\clearpage

\clearpage
\section{Mechanistic analysis of peripheral selection}
\label{app:peripheral-selection}

The arrows in Figure~\mainref{fig:peripheral-selection}b replay deterministic
action means from the initial observation, with verified zero hidden and
cell states for all five instructions. We apply the configured controller
limits over one action chunk, then unproject the resulting gaze
endpoints through the calibrated fisheye camera and project
them into the displayed cortical image. Reported angular changes are the
angles between each endpoint ray and the classy-boot reference ray. They
are illustrative single-scene effects, distinct from the pooled normalized
transfer measure. The replayed original-instruction endpoint differs from
the captured command endpoint by less than 0.00028 in normalized image coordinates.

Error probabilities use independent Jeffreys Beta$(1/2,1/2)$ priors and binomial likelihoods within each target group. The denominator includes successful trials with initial background gaze and a target fixation before displacement; a pre-target error means the first object landing was a distractor. Posterior medians and equal-tailed 95\% credible intervals are reported.

\subsection{Analysis captures and feature maps}
We analyze the five-object, three-shoe evaluation's foveated eight-GPU
seed-51 checkpoint. A separate instrumented replay of the 2,000-trial
cache yields 1,738 successes with deterministic actions and physics/visual
randomization. It supplies fixation and probe analyses, separately from
the original 1,752 successes in Figure~\mainref{fig:swaps-success}D.
Additional captures supply intervention inputs and maps; real recordings
are not pooled here.

The illustrative maps in Figure~\mainref{fig:peripheral-selection}b precede
object displacement, with object centers $8.9^\circ$--$43.5^\circ$ from gaze.
Visible sneaker content has no assigned token center in this view.
Visual tokens remain fixed while language tokens and masks change.
C1/C2/C4 use symmetric scales shared across instructions and scene times.
These maps precede recurrence and do not change any cohort estimate.

The spatial bottleneck described in Section~\mainref{sec:perception} contains
256 values, which join 256-dimensional CLS and project to 128 visual features.
With 267 state and 40 tactile features, they form the shared 435-dimensional
LSTM/bypass input. The bypass joins normalized LSTM output before the final
MLP. Final language outputs are discarded; their incoming keys/values remain read.

\subsection{Bayesian analysis of first-error choices}
For the first-error choices described in Section~\mainref{sec:peripheral-selection},
we fit the probability of choosing candidate $j$ in trial $i$:
\begin{equation}
 P(J_i=j\mid J_i\ne\mathrm{target})=
 \frac{\exp(\beta S_j+\gamma E_{ij}/10^\circ+\eta\log A_{ij})}
 {\sum_{k\in\mathcal D_i}\exp(\beta S_k+\gamma E_{ik}/10^\circ+\eta\log A_{ik})}.
 \label{eq:peripheral-choice}
\end{equation}
Here $S_j$ indicates a shoe, $E_{ij}$ is eccentricity from the preceding
fixation, $A_{ij}$ is angular footprint estimated from the mesh hull
(not exact visible area), and $\mathcal D_i$ contains all four distractors.
Separate fits by target group use independent $N(0,1.5^2)$ coefficient
priors. Candidate availability enters the likelihood. Per-object odds
$\exp(\beta)$ are posterior medians with equal-tailed 95\% credible intervals.

Raw shoe shares are 202/293 (68.9\%) and 167/254 (65.7\%), against
availability references of 50\% and 75\%, respectively. Fist-to-cup errors drive
the pooled non-shoe effect most strongly; the cup-specific interval
includes neutrality. Five fixed identities confound category with appearance.

\clearpage
\subsection{Activation substitutions and controls}
From a separate capture of the first 400 cache trials, we retain 317 first
observations with original targets at least
$10^\circ$ from gaze, including failures. Four alternative instructions
yield 1,268 comparisons; alternatives need not be peripheral. Visual/body
inputs and prior hidden/cell states (initially zero) remain fixed.
Patches substitute alternative-instruction activations and recompute
downstream layers; channel patches replace the selected channels at all 64 locations.

The gaze outcome $g$ is the commanded change in tilt and pan over one
action chunk, expressed in retinal radii. We unproject the initial
fixation and the commanded endpoint through the calibrated fisheye
camera and compute $g=(\tau_{\rm end}-\tau_{\rm start},
\psi_{\rm end}-\psi_{\rm start})/r_{\max}$. We use the endpoint after
applying the action limits and before image-boundary clipping or
simulator integration.
For full-swap and patch-induced changes, aligned transfer is
\begin{equation}
 T=\frac{\sum_i\langle\Delta g_i^{\rm patch},\Delta g_i^{\rm full}\rangle}
 {\sum_i\|\Delta g_i^{\rm full}\|_2^2}.
 \label{eq:peripheral-transfer}
\end{equation}
Larger full-swap effects receive more weight. One means the same pooled
aligned component, not identical vectors. Scores are signed, unclipped,
and nonadditive. Intervals use 2,000 whole-scene bootstrap resamples,
retaining all four alternatives. The spatial intervention replaces the
full $64\times4$ channel tensor; the LSTM intervention replaces its newly
computed output, and the bypass intervention replaces the parallel
post-attention input to the final MLP.

Incoming-message controls operate on attention-weighted messages before
output projection. Joint patches recompute L2 on altered L1 outputs using
each layer's full donor message. Removal zeros messages under both
instructions without renormalization; equalization preserves language
mass and CLS weights while equalizing valid language-key weights.
Gaze loss is $L=1-R$, where $R$ is remaining instruction contrast using
Eq.~\eqref{eq:peripheral-transfer}. Across both layers, incoming-language
loss is 0.544 [0.499, 0.589] under equalization and 0.621 [0.582, 0.658]
under removal. Donor transfer is 0.610 [0.567, 0.654].

The L1 CLS value is instruction-independent, but softmax competition with
language changes its weight: a CLS-message patch can reflect gating rather
than instruction content. Partial patches mix weights from different passes
and need not sum to one; joint effects are not additive content contributions.
L2 visual-query edits leave final CLS unchanged, whereas L1 edits can
influence it through L2. Unread final language-query outputs are distinct
from incoming language keys/values, which still influence the policy.

\subsection{Complementary decoding and scope}
Of 1,586 initially peripheral trials ($\geq10^\circ$), oracle token-center
mesh assignment retains 939 with target and distractor coverage. Mean
regional features feed regularized conditional-softmax linear probes
with five trial-held-out folds; pairwise AUC ranks targets against
represented distractors. Known regions and zero-coverage exclusions do
not remove geometric confounds. Table~\ref{tab:peripheral-probes} compares
different measurements and populations.

\begin{table}[htbp]
  \centering
  \small
  \begin{tabular}{@{}lcc@{}}
    \toprule
    Representation & Probe AUC, 939 trials & Gaze transfer, 317 scenes\\
    \midrule
    Channel 1 & 0.738 [0.719, 0.759] & 0.037 [0.027, 0.048]\\
    Channel 2 & 0.722 [0.700, 0.744] & 0.213 [0.182, 0.244]\\
    Channel 3 & 0.595 [0.571, 0.618] & $-0.001$ [$-0.004$, 0.002]\\
    Channel 4 & 0.721 [0.699, 0.744] & 0.248 [0.210, 0.285]\\
    All four & 0.766 [0.746, 0.786] & 0.668 [0.621, 0.713]\\
    L2 norm & 0.632 [0.608, 0.657] & Not intervened\\
    \bottomrule
  \end{tabular}
  \caption{Complementary readout and intervention tests. Brackets give
  95\% trial/scene-bootstrap intervals. Decodability is not command transfer.}
  \label{tab:peripheral-probes}
\end{table}

Offline substitutions can leave
the training distribution and do not establish grasp effects, feature
dispensability, or a circuit causing fixation errors.

\clearpage
\section{Extensions to Galbot and SO-101}
\label{app:embodiments}

\paragraph{Shared perception, distinct controllers.}
Both policies use frozen DINOv3-S+ visual and frozen language features,
two fusion blocks, four attention heads, and a four-channel spatial
bottleneck. Galbot uses two shared recurrent layers and one arm-specific
recurrent layer per arm; SO-101 uses a feed-forward actor.
Galbot is evaluated with right-arm conditioning and its left arm held
at the trained parked configuration. Stereo head cameras supply
$128\times128$ retinal inputs per eye. Each 15\,Hz policy decision
predicts four motor commands executed at 60\,Hz and one gaze correction
applied at the start of the chunk. The physical neck tracks the held gaze
direction; software retinal offset compensates for its lag. Samples
outside the physical cameras' fields of view are masked to black.

\paragraph{Galbot five-object, three-shoe evaluation.}
We evaluate the final checkpoint using deterministic actions, PhysX/Isaac
RTX, and terminal randomization. The same 2,000 benchmark trials preserve
object identities, targets, grid assignments, and headings, with table-relative
coordinates translated to Galbot's table position. Scoring and termination
criteria match the Rizon--Sharpa evaluation.
\GalbotOutcomeSentence

\begin{table}[htbp]
  \centering
  \GalbotTargetTable{}
  \caption{Galbot right-arm results on all 2,000 cached benchmark trials.
  Times are measured to first goal entry, conditional on success.}
  \label{tab:galbot-swaps}
\end{table}

\paragraph{Controlled eye--head illustration.}
Figure~\mainref{fig:embodiments}a uses a staged scene with the same five objects,
a stationary sneaker target, and manipulation joints held at home.
A commanded gaze step replaces the policy's gaze action for this
illustration only; the original neck servo, camera calibration, and
visibility mask are retained. Software gaze additionally stabilizes retinal
roll as the neck follows. Retinal frames are captured at 60\,Hz.
Eye--head offset is the angle between mean binocular gaze and the physical
optical axis. Cyan rays converge at the triangulated binocular fixation.
The fraction of valid retinal samples rises from \DemoEarlyCoverage\%
to \DemoLateCoverage\%, averaged across eyes and counting image corners;
the aligned view therefore need not reach 100\%.
This isolates lag compensation, without estimating typical policy
saccades or recovery times. The scored benchmark uses learned actions
throughout, without the staged layout or arm constraint.

\paragraph{SO-101 numbered-vial evaluation.}
Checkpoint 4,999 is evaluated on 512 first episodes, balanced across eight
physical reset phases and four vial numbers. Deterministic evaluation
uses a 20\,s horizon and
cached training reset states; it is not a held-out scene generalization
test. Training-only oracle gaze supervision
targets the vial before grasping and the matching slot afterward.
Figure~\mainref{fig:embodiments}b uses native OVRTX policy recordings from a
successful home-start episode, with the wrist-camera housing removed
as in training.

\end{document}